\documentclass[11pt]{article}

\usepackage{microtype}
\usepackage{graphicx}
\usepackage{subcaption}
\usepackage{booktabs}
\usepackage{microsoft-tech-report}
\usepackage{amsmath}
\usepackage{amssymb}
\usepackage{mathtools}
\usepackage{bm}
\usepackage{multirow}
\usepackage{array}
\usepackage{colortbl}
\usepackage{capt-of}
\usepackage{enumitem}
\usepackage{xspace}
\usepackage{placeins}
\usepackage{hyperref}
\usepackage[capitalize,noabbrev]{cleveref}

\definecolor{trellisgreen}{RGB}{47,97,86}

\hypersetup{
  colorlinks=true,
  linkcolor=msftblue,
  citecolor=msftblue,
  urlcolor=msftblue,
  pdftitle={A Unified 3D Generation Model for the Agent Era},
  pdfauthor={Jianfeng Xiang, Sicheng Xu, Ruicheng Wang, Zelong Lv, Yue Dong, Jiaolong Yang}
}

\renewcommand{\paragraph}[1]{\vspace{0.38em}\noindent\textbf{#1}\hspace{0.4em}}

\input{t1lmr.fd}
\DeclareFontShape{T1}{lmr}{bx}{sc}{<-> ssub * lmr/m/sc}{}
\DeclareFontShape{T1}{lmr}{b}{sc}{<-> ssub * lmr/m/sc}{}

\newcommand{\method}{\textsc{Trellis.3}\xspace}
\techreportshorttitle{A Unified 3D Generation Model for the Agent Era}

\begin{document}
\thispagestyle{empty}

\noindent
\begin{minipage}[c]{0.5\linewidth}
\raggedright
\raisebox{-0.5\height}{\msftbrandmark}
\end{minipage}
\begin{minipage}[c]{0.49\linewidth}
\raggedleft
{\msftdatefont\small\color{msftgray}December 2026}
\end{minipage}\par
\vspace{0.35em}
\noindent{\color{msftline}\rule{\linewidth}{0.8pt}\par}

\vspace{1.0em}
\begin{center}
{\msfttitlefont\fontsize{20}{26}\selectfont\color{msftdark}%
\resizebox{0.95\linewidth}{!}{A Unified 3D Generation Model for the Agent Era}\par}
\vspace{1.1em}
{\normalsize\rmfamily\color{msftdark}
Jianfeng Xiang$^{1,2,*}$\qquad Sicheng Xu$^{2}$\qquad Ruicheng Wang$^{3,2,*}$\qquad Zelong Lv$^{3,2,*}$\\[0.25em]
Yue Dong$^{2}$\qquad Jiaolong Yang$^{2}$\\[0.55em]
{\small\color{msftgray}$^{1}$Tsinghua University\qquad $^{2}$Microsoft Research\qquad $^{3}$USTC}\par}
\vspace{0.4em}
{\small\url{https://microsoft.github.io/TRELLIS.3}\par}
\end{center}
\begingroup
\renewcommand{\thefootnote}{\fnsymbol{footnote}}
\footnotetext[1]{Work done during internship at Microsoft Research.}
\endgroup

\vspace{0.55em}
\begin{msfttitlebox}
\setlength{\parindent}{0cm}
\setlength{\parskip}{0cm}
\begin{abstract}
In the agent era, 3D creation is increasingly shifting from single-pass synthesis toward closed-loop workflows that flexibly compose generation, inspection, and modification.
Existing 3D generative systems, however, typically rely on specialized models trained for individual stages of a predefined workflow.
We introduce \textbf{\textsc{Trellis.3}}, a unified 3D generative foundation model that decouples model training from workflow design.
We formulate diverse 3D operations as conditional geometry generation within a designated spatial domain, guided by semantic references, 3D spatial cues, and clean geometric context.
By varying the domain, resolution, and conditions, an agent can use the same model to generate coarse shapes, refine surface details, complete missing regions, edit local geometry, extend scenes, or synthesize individual parts from references.
To realize this formulation, we develop a VAE-free, local--global 3D Diffusion Transformer that performs flow matching directly on an explicit surface-displacement field, supporting open and non-manifold topologies while preserving untouched regions without re-encoding drift.
Despite being designed to support a wide range of 3D operations, \textsc{Trellis.3} achieves state-of-the-art image-to-3D generation quality.
Beyond standalone generation, agents can compose its capabilities at inference time, independently or in collaboration with human creators, to enable diverse workflows, including ultra-high-resolution asset generation, large-scale scene generation, reference-guided part decomposition, multi-turn editing, and generative 3D reconstruction.
By unifying diverse geometric operations within a single model, \textsc{Trellis.3} opens new possibilities for flexible, agent-driven 3D content creation.
\end{abstract}
\end{msfttitlebox}
\suppressfloats[t]

\begin{figure}[!t]
  \centering
  \includegraphics[width=\textwidth]{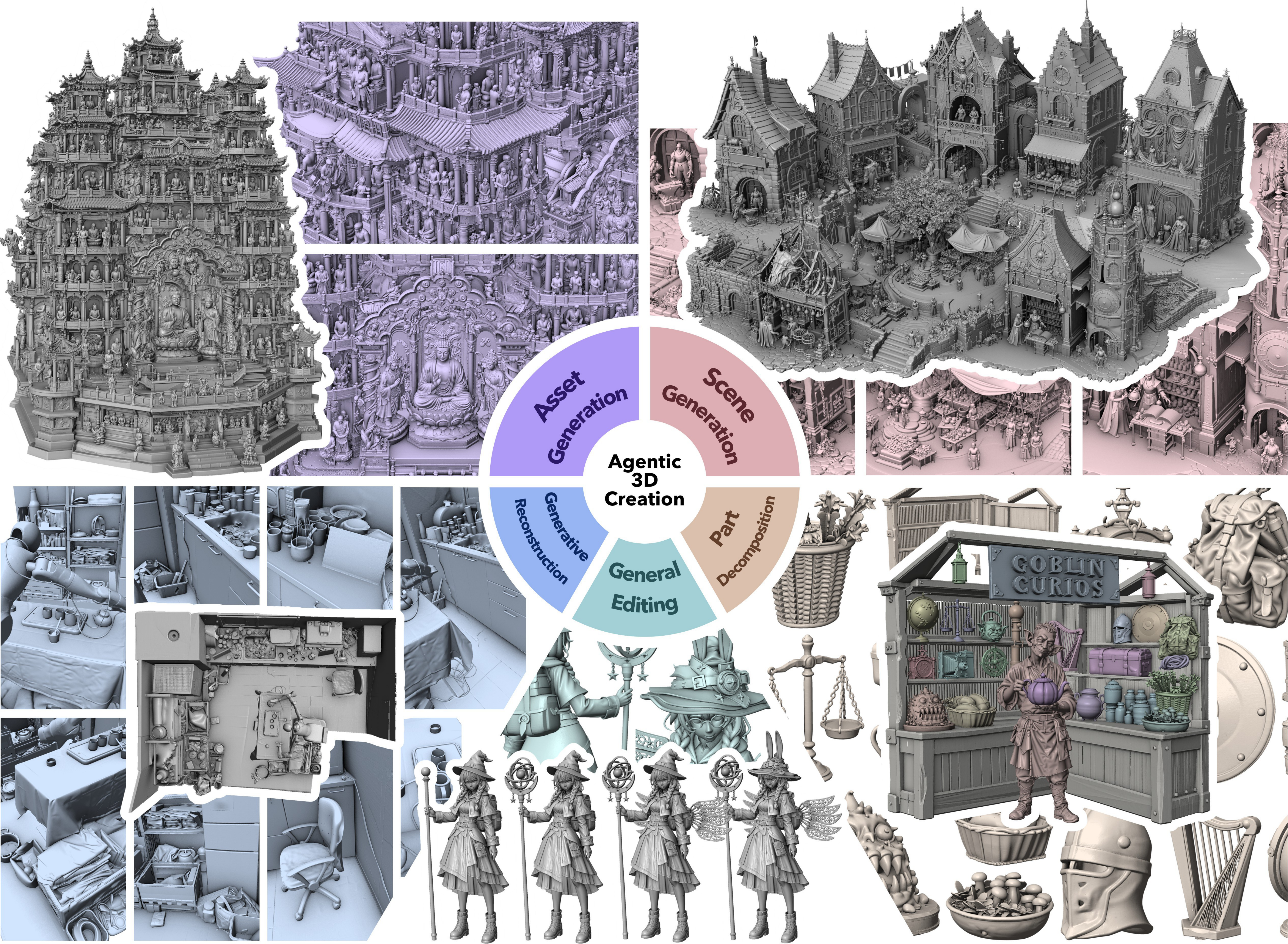}
  \caption{\textbf{\textsc{Trellis.3} as a unified geometric engine for agentic 3D creation.} Operating directly on explicit surface-displacement fields without a 3D VAE, a single model supports agents in a closed \emph{generate--inspect--modify} loop to drive ultra-high-resolution \textbf{asset carving}, large-scale \textbf{scene generation}, reference-guided \textbf{part decomposition}, multi-turn \textbf{local editing}, and \textbf{generative scene reconstruction}.}
  \label{fig:teaser}
\end{figure}

\section{Introduction}
\label{sec:introduction}

Recent 3D generative foundation models~\cite{xiang2024trellis,xiang2025trellis2,zhang2024clay,li2024craftsman,chen2024dora,zhao2025hunyuan3d2,li2025triposg,he2025sparseflex,li2025sparc3d} have made remarkable progress in synthesizing 3D assets from text or image prompts.
Yet 3D creation is rarely a one-shot process.
A sculptor starts from a rough block-out, inspects the emerging form from different viewpoints, and progressively adds components, corrects proportions, and carves fine surface details.
Multimodal agents can follow a similar \emph{generate--inspect--modify} process.
When a local flaw or new design intent arises, an agent powered by a frontier MLLM~\cite{anthropic2026fable5,openai2026gpt6astra,google2026gemini4hydrogen} should be able to inspect intermediate geometry and make targeted edits, with or without a human in the loop.
Instead of regenerating the entire shape, the agent can refine a surface, replace a component, or extend the shape while keeping the rest intact.
Supporting such workflows calls for 3D generative models whose capabilities can be flexibly composed across tasks, regions, and scales.

Existing 3D generative systems, however, are typically built around predefined workflows, with individual models trained for specialized roles.
For instance, \textsc{Trellis}~\cite{xiang2024trellis} and \textsc{Trellis.2}~\cite{xiang2025trellis2} train one network to predict coarse voxel occupancy and another to synthesize fine-grained geometry in a sparse latent space.
Downstream operations such as shape completion~\cite{cheng2023sdfusion,chu2023diffcomplete}, part generation~\cite{chen2025partgen,lin2025partcrafter,yang2025omnipart}, local editing~\cite{erkoc2025preditor3d,li2026voxhammer,ye2026nano3d}, and detail refinement~\cite{wu2024unique3d} often require additional task-specific models.
Differences in what these models predict and how they are conditioned limit their reuse across tasks and generation stages.
Even when the models can be chained together, passing intermediate geometry between them often requires decoding a mesh from one latent space and re-encoding it into another through a pre-trained 3D Variational Autoencoder (VAE).
Repeated conversions can introduce seams at edit boundaries and accumulate reconstruction errors even in regions intended to remain unchanged.

We introduce \textbf{\textsc{Trellis.3}}, a unified 3D generative foundation model that decouples model training from workflow design.
Rather than training a specialized model for each stage, we train a single model whose capabilities can be freely composed at inference time.
Our key insight is that diverse 3D operations reduce to a single problem: \emph{conditional geometry generation within a designated 3D target domain $\Omega$}.
The domain specifies where geometry may change, from a full volume to a local box, a cavity, or a thin surface shell.
Three decoupled conditions guide generation: semantic references specify the desired content, 3D-registered visual features and point clouds anchor geometry in space, and clean surrounding geometry guides boundary continuation.
By varying the target domain and conditioning signals, we unify generation \emph{horizontally} across whole-shape synthesis, detail refinement, completion and editing, spatial outpainting, and reference-guided part generation.
\emph{Vertically}, the same model unifies coarse structure discovery and fine-grained synthesis: the predicted surface defines a narrow target shell on a finer grid.
We can thus supervise individual generation problems across tasks and scales without prescribing how they are composed into complete workflows.\looseness=-1

\begingroup
\clubpenalty=10000
To avoid repeatedly encoding and decoding intermediate geometry, we develop a VAE-free, local--global single-stream 3D Diffusion Transformer (DiT) that performs flow matching directly on an explicit geometric field.
The DiT makes high-resolution generation tractable by compressing each voxel macro-block into a single token for global attention while retaining fine-grained features through local skip connections.
The predicted field can be reused across successive edits without re-encoding drift.
For the underlying geometric representation, we adopt a surface-displacement field that assigns each voxel center a vector pointing to its nearest surface point.
Unlike signed distances, these vectors require no inside/outside distinction and can therefore represent open sheets and non-manifold junctions.
Unlike unsigned distances, they pass smoothly through zero across regular surface patches, so interpolating the fields of two nearby parallel surfaces preserves an intermediate zero crossing.
We smoothly map each vector onto the unit 3-sphere $\mathbb{S}^3$, yielding a bounded four-channel field.
\par\endgroup

With a single trained checkpoint, \textsc{Trellis.3} supports both predefined workflows and those dynamically composed by agents at inference time (\cref{fig:teaser}).
For standalone image-to-3D generation, we construct a coarse-to-fine pipeline by repeatedly invoking the same model across spatial resolutions, leveraging emergent 3D--2D correspondences for camera self-calibration and image-aligned detail refinement.
Despite being designed to support a wide range of 3D operations, \textsc{Trellis.3} achieves state-of-the-art image-to-3D generation quality in this pipeline, as demonstrated by automatic metrics, multimodal assessments, and human preference studies.

In a closed \emph{generate--inspect--modify} loop, an agent can inspect the evolving shape and decide where and how to intervene.
For example, when sculpting a Thousand-Buddha stele, the agent spots fused fingers and revises the visual reference to guide local re-carving.
To restore a missing platform, it instead specifies a 3D box around the gap and uses the surrounding geometry as context.
We demonstrate this flexibility across ultra-high-resolution asset generation, large-scale scene generation, reference-guided part decomposition, multi-turn editing, and generative 3D reconstruction.
We envision \textsc{Trellis.3} enabling artists and agents to work together on a shared 3D asset, refining it as creative intent evolves.

\section{Related Work}
\label{sec:related-work}

\paragraph{3D Generative Representations.}
Beyond neural fields and 3D Gaussians~\cite{park2019deepsdf,mildenhall2020nerf,kerbl20233d}, most mesh generators extract scalar SDF isosurfaces via grid contouring or deformable grids~\cite{ju2002dual,shen2023flexicubes,li2025sparc3d}.
However, global inside/outside sign assumptions struggle with open sheets, non-manifold junctions, and internal cavities.
Unsigned and shell-modulated fields~\cite{chibane2020ndf,guillard2022meshudf,liu2023gshell,yu2024surfd} and \emph{Geometry Distributions}~\cite{zhang2025geomdist} relax this watertight constraint, but suffer from zero-set gradient discontinuities, coupled shell fields, or per-shape network fitting.
Isosurface-free voxel formulations, such as Faithful Contouring~\cite{luo2025faithful} and O-Voxel~\cite{xiang2025trellis2}, instead capture arbitrary topology via local dual vertices and discrete crossing flags.
Yet they still require a 3D VAE to map these discrete attributes into a continuous latent space.
Building upon Vector Fields (VFs)~\cite{yang2023nvf}, our method models geometry as a smooth displacement field that naturally supports arbitrary topology, spatial interpolation, and direct VAE-free flow matching.

\paragraph{3D Generative Foundation Models.}
Early 3D generation relied on 2D score distillation~\cite{poole2022dreamfusion,liu2023zero1to3}, implicit weight diffusion~\cite{jun2023shap}, or feed-forward single-image reconstruction~\cite{hong2023lrm} before converging on diffusion transformers~\cite{peebles2023scalable} and flow matching~\cite{lipman2022flowmatching,liu2023flow,albergo2023building} in native 3D latent spaces.
Within this \emph{3D VAE + latent diffusion} paradigm, one major branch compresses shapes into global 1D latent token sets (VecSets)~\cite{zhang20233dshape2vecset,zhang2024clay,li2024craftsman,chen2024dora,zhao2025hunyuan3d2,li2025triposg}.
While effective for holistic synthesis, 1D token sets lack explicit 3D grid anchors needed for local spatial addressing.
A second branch preserves 3D spatial structure via triplanes~\cite{wu2024direct3d} or sparse voxel and octree grids~\cite{ren2024xcube,xiong2025octfusion}.
This line progressed from Structured 3D Latents (SLAT) in \textsc{Trellis}~\cite{xiang2024trellis} and high-resolution sparse transformers~\cite{he2025sparseflex,wu2025direct3ds2,chen2025ultra3d} to O-Voxel latents in \textsc{Trellis.2}~\cite{xiang2025trellis2} and pixel-aligned 3D back-projection~\cite{li2026pixal3d}.
Despite these advances, both branches remain bottlenecked by a pre-trained 3D VAE that caps surface fidelity, constrains latent resolution, and accumulates re-encoding drift across multi-turn edits.
Direct3D-V3~\cite{wu2026direct3dv3} bypasses the 3D VAE by applying a diffusion transformer directly to SDF voxel grids.
Inspired by recent VAE-free diffusion and flow transformers in 2D~\cite{hoogeboom2025sid2,chen2025pixelflow,li2026jit,yu2026pixeldit}, we instead model an explicit surface-displacement field with a single 3D DiT across tasks and spatial scales.

\paragraph{Controllable 3D Subtasks and Applications.}
Existing methods typically address downstream 3D tasks with specialized or latent-space pipelines for local editing~\cite{erkoc2025preditor3d,li2026voxhammer,ye2026nano3d,ye2026buffalo}, shape completion~\cite{cheng2023sdfusion,chu2023diffcomplete}, part generation~\cite{dong2025copart,ding2025fullpart,chen2025partgen,lin2025partcrafter,yang2025omnipart}, detail refinement~\cite{wu2024unique3d}, scene generation and outpainting~\cite{wu2024blockfusion,meng2025lt3sd,engstler2025syncity}, and generative 3D reconstruction~\cite{huang2025cupid,schmid2026genrecon,noguchi2026t3lescope}.
Even recent training-free or multi-chunk approaches rely on inversion-based feature replacement or latent chunk blending~\cite{li2026voxhammer,ye2026nano3d,engstler2025syncity,schmid2026genrecon,noguchi2026t3lescope}.
In contrast, our framework unifies all these capabilities into a single VAE-free target-domain operator with lossless context preservation.

\paragraph{3D Agents and Closed-Loop Workflows.}
LLM- and VLM-driven 3D systems have evolved from open-loop procedural scripting, asset retrieval, and shape-to-code translation~\cite{sun20233dgpt,yang2024holodeck,dai2025meshcoder} to closed-loop \emph{generate--inspect--modify} workflows~\cite{hu2024scenecraft,huang2024blenderalchemy,chen2025idea23d,gu2025blendergym,pfaff2026scenesmith}.
However, current agents are restricted to editing procedural Blender scripts~\cite{hu2024scenecraft,huang2024blenderalchemy,gu2025blendergym} or re-invoking one-shot 3D generators~\cite{chen2025idea23d,pfaff2026scenesmith}.
Our model bridges this gap by providing a spatially addressable, zero-drift geometric primitive tailored for multi-turn agentic execution.

\section{A Unified 3D Generation Model}
\label{sec:method}

Our goal is to build a unified 3D generative model whose capabilities can be freely composed into diverse workflows at inference time.
To this end, we formulate 3D operations across tasks and resolutions as conditional geometry generation within a designated target domain $\Omega$ (\cref{sec:formulation}).
We represent geometry directly as a surface-displacement field (\cref{sec:representation}) and develop a VAE-free, local--global 3D Diffusion Transformer that performs flow matching on this field under decoupled semantic, spatial, and geometric conditions (\cref{sec:architecture}).
We construct a multi-task training corpus (\cref{sec:data_construction}) and train the model through a two-stage progressive curriculum (\cref{sec:training}).

\subsection{Unified Target-Domain Generation}
\label{sec:formulation}

Whether creating an asset from scratch or modifying a local part in a closed-loop workflow, diverse 3D generative operations reduce to a single problem: synthesizing geometry within a designated \emph{target domain} $\Omega$.
Depending on the operation, $\Omega$ may span a full bounding volume, a local component box, an enclosed cavity, or a thin near-surface shell.
We partition the canonical $R^3$ voxel grid into macro-blocks of $16^3$ voxels each and define $\Omega\subseteq\{0,\ldots,R/16-1\}^3$ as the set of target block indices.
We formulate all such operations through a single conditional flow-matching operator $\mathcal G_\theta$ that samples the geometric field within $\Omega$ given three complementary conditioning signals:
\begin{equation}
  G_{\Omega}^{\text{out}} = \mathcal{G}_\theta(\Omega, \mathcal{C}_{\text{sem}}, \mathcal{C}_{\text{spat}}, \mathcal{C}_{\text{geom}}).
  \label{eq:unified_operator}
\end{equation}
\emph{Semantic conditions} $\mathcal C_{\text{sem}}$ combine a task-specific system prompt with references such as text, images, or part crops to specify \emph{what} to generate;
\emph{spatial cues} $\mathcal C_{\text{spat}}$ provide 3D-registered image features or point clouds to guide \emph{where} the geometry aligns;
and \emph{geometric context} $\mathcal C_{\text{geom}}=G_{\Omega_{\text{ctx}}}$ supplies the clean field on selected exterior blocks ($\Omega_{\text{ctx}}\cap\Omega=\varnothing$) to guide \emph{how} new surfaces join existing ones.

\paragraph{Horizontal unification across tasks.}
Rather than introducing task-specific networks or prediction heads, we unify diverse 3D operations as instances of the same field prediction problem under different target domains and conditioning signals.
The system prompt guides how the model interprets the same reference image: for whole-shape synthesis, it directs attention to the object's overall form and proportions; for local refinement, it emphasizes surface details while coarse surface points guide their placement.
The model learns to complete missing regions from surrounding geometry, a capability we reuse for local editing by changing the visual reference. For outpainting, we supply context along the shared face of an adjacent box.

Even within a fixed target box, the choice of conditions can change the operation. To replace a teapot's handle, we supply the adjacent surface as clean context to guide the attachment.
To generate the handle as a separate part, we instead identify it with a mask and use the teapot's point cloud as a spatial cue. The points guide scale and pose while leaving the model free to complete the hidden contact surface.

\paragraph{Vertical unification across resolutions.}
The number of voxels in a dense volume grows cubically with resolution, motivating coarse-to-fine generation that concentrates computation near the surface.
Prior systems~\cite{xiang2024trellis,xiang2025trellis2} assign structure discovery to a coarse occupancy generator and detail synthesis to a separate sparse latent generator.
We instead unify both stages by predicting surface displacements in voxel units (\cref{sec:representation}), using the same mesh to provide supervision at different grid resolutions.
The natural self-similarity of 3D geometry further motivates sharing a predictor across scales.
A component that fills the grid as a standalone object may occupy only a few blocks in a larger assembly, allowing the model to learn the same structure both as a global shape and as a local detail.

During training, the ground-truth mesh defines the fine-scale target shell. At inference, we select the shell on the finer grid from the surface predicted over the full coarse volume.
The same model then generates the finer field from fresh Gaussian noise, optionally guided by coarse surface points.

\paragraph{Composing operations.}
We can reuse the geometry generated by one operation in three ways.
The predicted surface can define a target shell on a finer grid, points sampled from it can guide the placement of a new part, and the field itself can serve as clean context for a local edit.
To edit a field $G$ on a fixed grid, we initialize $\Omega$ with Gaussian noise, read clean field values from $\Omega_{\text{ctx}}$, and write the result only to $\Omega$:
\begin{equation}
G'(\mathbf b)=
\begin{cases}
G_\Omega^{\text{out}}(\mathbf b), & \mathbf b\in\Omega,\\
G(\mathbf b), & \mathbf b\notin\Omega .
\end{cases}
\label{eq:write}
\end{equation}
Successive edits therefore preserve the field exactly outside the union of their target domains.

This formulation offers three benefits:
\emph{(i) cross-task knowledge sharing} allows whole-shape synthesis, local editing, and part generation to share a common geometric prior;
\emph{(ii) composability across tasks and scales} lets us refine selected regions at higher resolution, for example after replacing a part or extending a scene; and
\emph{(iii) workflow independence} follows from training the model on individual operations, leaving practitioners and autonomous agents free to compose them into different workflows at inference time.

\subsection{Surface Displacement Field}
\label{sec:representation}

\begin{figure}[t]
  \centering
  \begin{minipage}[t]{0.485\textwidth}
    \centering
    \includegraphics[width=\linewidth]{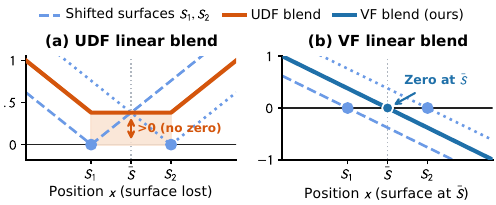}
    \caption{\textbf{Interpolation between parallel surfaces.} \textbf{(a)} The mean unsigned distance to $S_1$ and $S_2$ stays positive. \textbf{(b)} The mean displacement crosses zero at the midway plane~$\bar S$.}
    \label{fig:udf_vs_vf}
  \end{minipage}\hfill
  \begin{minipage}[t]{0.485\textwidth}
    \centering
    \includegraphics[width=\linewidth]{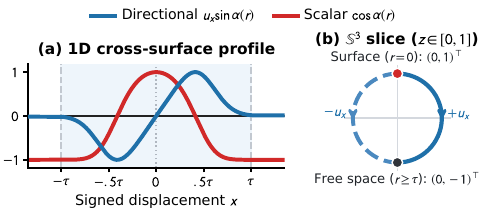}
    \caption{\textbf{Spherical parameterization.} \textbf{(a)} Across the surface, $u_x\sin\alpha(r)$ crosses zero and $\cos\alpha(r)$ peaks smoothly at $r=0$. \textbf{(b)} The trajectory on $\mathbb{S}^3$ starts at $(\mathbf{0},1)^\top$ and approaches the free-space pole $(\mathbf{0},-1)^\top$ as distance increases.}
    \label{fig:sphere_mapping}
  \end{minipage}
\end{figure}

To reuse generated geometry as clean context, we perform flow matching directly on an explicit geometric field.
We seek a field defined at every grid point whose values vary smoothly across regular surface patches, so that interpolating nearby surface positions yields a meaningful intermediate surface~\cite{skorokhodov2025diffusability,xu2026ifid}.
Surface-cell representations such as Faithful Contouring~\cite{luo2025faithful} and O-Voxel~\cite{xiang2025trellis2} combine discrete crossing flags with attributes defined only on surface-intersecting cells. These attributes have no counterpart in empty cells when a surface moves.
Among continuous volumetric fields, signed distance functions require a consistent inside/outside distinction, which is ill-defined for open sheets and non-manifold junctions~\cite{xiang2025trellis2}.
Unsigned distance fields lift this constraint, but averaging distances to two distinct parallel planes eliminates the zero level set (\cref{fig:udf_vs_vf}).
We instead assign each voxel center $\mathbf p$ a displacement $\mathbf d(\mathbf p)=\pi_S(\mathbf p)-\mathbf p$ to a nearest point $\pi_S(\mathbf p)\in\arg\min_{\mathbf q\in S}\|\mathbf q-\mathbf p\|_2$ on the surface $S$~\cite{yang2023nvf}.
Where the nearest point is unique, the displacement passes continuously through zero across the surface. For two parallel planes, averaging their displacement fields gives the displacement field of the midway plane.

\paragraph{Spherical parameterization.}
Truncating the displacement magnitude bounds its range but retains variations in direction far from the surface.
We instead encode distance as an angle on the unit sphere $\mathbb S^3$, preserving small displacements near the surface while mapping distant points toward a common pole regardless of direction.
Let $r=R\|\mathbf d\|_2$ be the distance in voxels on $[-0.5,0.5]^3$ and $\mathbf u$ the displacement direction.
\begin{equation}
  \boldsymbol{\phi}(\mathbf p) = \big(\mathbf u\sin\alpha(r),\,\cos\alpha(r)\big), \qquad
  \alpha(r) = \pi\tanh(z+2z^3), \qquad z = r/\tau,
  \label{eq:sphere_map}
\end{equation}
where $\tau=8$ voxels.
The first three channels vary nearly linearly with displacement near the surface and decay toward zero in distant free space.
The fourth distinguishes the two: it equals $1$ on the surface and approaches $-1$ far away (\cref{fig:sphere_mapping}).
For flow matching, we use $G_\Omega(\mathbf p)=\boldsymbol{\phi}(\mathbf p)/3$ at each voxel center in the target domain.

\paragraph{Mesh extraction.}
We invert the spherical mapping to recover the displacement vector at each voxel.
We then apply sparse Marching Cubes~\cite{lorensen1987marching} to the displacement magnitudes at a small positive isovalue and project the resulting vertices onto the surface using the predicted displacements.
\Cref{app:field} provides further implementation details.

\subsection{Local--Global 3D Diffusion Transformer}
\label{sec:architecture}

\begin{figure}[t]
  \centering
  \includegraphics[width=\textwidth]{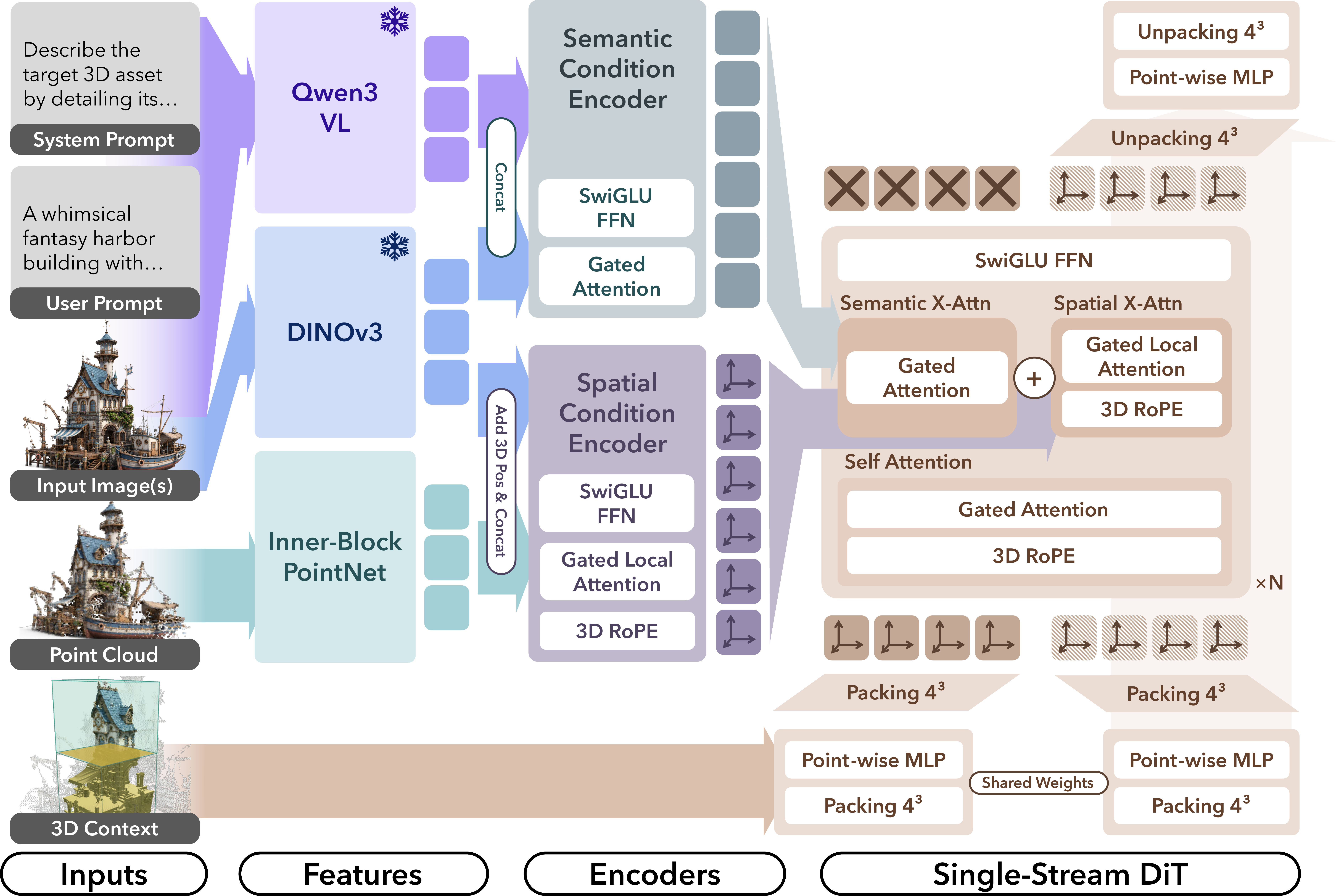}
  \caption{\textbf{Local--global 3D DiT.} A shared encoder packs noisy target blocks and clean context into a single token stream. The DiT attends to semantic references globally and spatial cues locally. The decoder combines target tokens with local skip features to recover voxel-level detail.}
  \label{fig:architecture}
\end{figure}

We instantiate the denoiser $f_\theta$ of the unified generative operator $\mathcal G_\theta$ as a single-stream 3D Diffusion Transformer~\cite{peebles2023scalable} that couples a local--global voxel-field backbone with dedicated conditioning pathways (\cref{fig:architecture}).
Modeling high-resolution displacement fields directly without a VAE requires substantial token compression to keep global 3D attention tractable while preserving fine intra-block geometry.
To reconcile these requirements, we compress each voxel block into a single token for global attention while retaining its local features through skip connections.
This compression is internal to each denoising step: the diffusion process operates directly on the full-resolution displacement field.

\paragraph{Local--global backbone.}
We equip the DiT trunk with a two-stage packing encoder and a corresponding unpacking decoder.
Within each macro-block, the encoder groups $4\times4\times4$ voxel neighborhoods via space-to-depth rearrangement, followed by a linear projection and two timestep-modulated SwiGLU~\cite{shazeer2020glu} layers.
It retains the resulting $4^3$ grid of $384$-dimensional features for local decoding and projects the entire grid into a single $2048$-dimensional token.
The DiT trunk processes these tokens through $32$ layers of 3D RoPE~\cite{su2024roformer} self-attention, parallel cross-attention, and timestep-modulated SwiGLU feed-forward networks.
For each target block, the decoder modulates the local skip features with sub-block-specific shifts, scales, and gates predicted from the updated global token, then reconstructs the four-channel field at full voxel resolution via linear projection and depth-to-space rearrangement.

\paragraph{Decoupled conditioning.}
We integrate the three conditioning signals in \cref{eq:unified_operator} into the DiT trunk according to their spatial structure.
\emph{Semantic conditions} $\mathcal C_{\text{sem}}$ require no explicit 3D registration and thus enter the trunk through global cross-attention.
We prepend a task-specific system prompt to the multimodal references so that frozen Qwen3-VL-2B-Instruct~\cite{bai2025qwen3vl} encodes them in the context of the requested operation.
The semantic encoder fuses the resulting multimodal features with frozen DINOv3-ViT-L/16~\cite{simeoni2025dinov3} features through Transformer layers without positional embeddings.

\emph{Spatial conditions} $\mathcal C_{\text{spat}}$, by contrast, provide explicit 3D correspondences that we exploit through a parallel branch of windowed cross-attention.
For registered images, we anchor each DINOv3 patch feature at the mean 3D surface position of its foreground pixels.
For point clouds, PointNet~\cite{qi2017pointnet} aggregates local coordinates and pairwise products of normal components within each occupied block. These products are invariant to normal reversal, accommodating inconsistently oriented surfaces.
The spatial encoder projects both types of features into a shared embedding space.
Its self-attention and the corresponding cross-attention in the trunk both use 3D RoPE, with each $8^3$-block query window attending to spatial tokens within the window and a four-block halo on each side.

Since \emph{geometric context} $\mathcal C_{\text{geom}}$ shares the displacement-field representation of the target, we encode clean context blocks at $t=0$ alongside noisy target blocks at timestep $t$ using the same packing encoder.
We concatenate their tokens into a single stream for joint 3D self-attention and decode only the target tokens.

The semantic and spatial encoders each comprise five Transformer layers and share the trunk's width of $2048$ and $16$ attention heads.
All attention layers use QK-RMSNorm and per-head gated attention~\cite{qiu2025gated}. We examine the relationship between these gates and surface visibility in \cref{sec:specialization}.
The model has $3.88\text{B}$ trainable parameters and $2.43\text{B}$ frozen backbone parameters (\cref{tab:arch}).

\paragraph{Flow matching and Internal Guidance.}\label{sec:flow}
During training, we linearly interpolate between the clean target field $G_\Omega$ and standard Gaussian noise $\boldsymbol\epsilon$~\cite{lipman2022flowmatching,albergo2023building} while keeping the geometric context clean.
Following JiT~\cite{li2026jit}, we parameterize the velocity through a direct prediction of the clean displacement field, allowing the network to exploit the geometric regularity of the target.
Given the conditions $\mathcal C$ in \cref{eq:unified_operator} and $t\in[0,1]$, we have
\begin{equation*}
G_t=(1-t)G_\Omega+t\boldsymbol\epsilon,\qquad
\widehat G_\Omega=f_\theta(G_t,t;\Omega,\mathcal C).
\end{equation*}
For $t>0$, this parameterization yields the following target and predicted velocities:
\begin{equation}
\mathbf v^\star=\boldsymbol\epsilon-G_\Omega,\qquad
\widehat{\mathbf v}_\theta=(G_t-\widehat G_\Omega)/t .
\label{eq:velocity}
\end{equation}

For Internal Guidance~\cite{zhou2026ig}, a head at layer $4$ reuses the local decoder to produce an intermediate estimate $\widehat{G}_\Omega^{\text{inter}}$. We compute its velocity $\widehat{\mathbf{v}}_\theta^{\text{inter}}$ using \cref{eq:velocity} and train both predictions jointly:
\begin{equation}
  \mathcal{L}_{\text{flow}} = \mathbb{E}_{t, G_\Omega, \boldsymbol{\epsilon}}\!\left[\|\widehat{\mathbf{v}}_\theta - \mathbf{v}^\star\|_2^2 + \lambda_{\text{ig}}\|\widehat{\mathbf{v}}_\theta^{\text{inter}} - \mathbf{v}^\star\|_2^2\right], \qquad \lambda_{\text{ig}} = 0.5.
  \label{eq:flow_loss}
\end{equation}

At inference, we integrate the velocity from $t=1$ to $0$ using Euler steps, applying classifier-free guidance and Internal Guidance over their respective time intervals (\cref{eq:ig_infer}).
Internal Guidance extrapolates the final clean prediction away from the intermediate estimate before conversion to velocity, sharpening surface details without additional trunk evaluations.
Starting from $G_1\sim\mathcal N(\mathbf 0,\mathbf I)$, this integration yields the sampled field $G_\Omega^{\text{out}}=G_0$ in \cref{eq:unified_operator}.

\subsection{Multi-Task Data Construction}
\label{sec:data_construction}

\begin{figure}[!htbp]
  \centering
  \includegraphics[width=\linewidth]{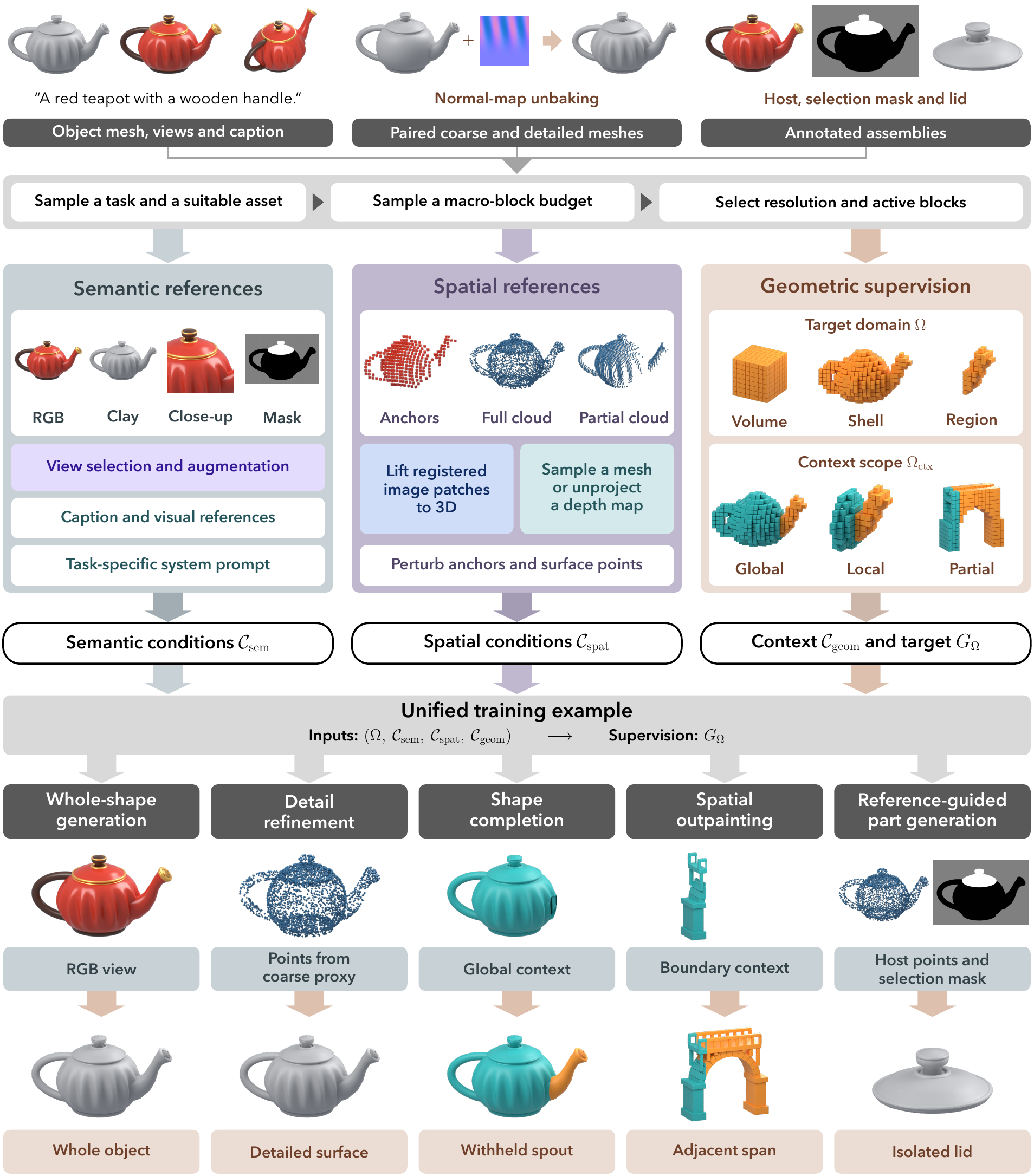}
  \caption{\textbf{Multi-task data construction.} \textbf{Top:} A synthetic teapot illustrates three sources of supervision: object meshes with rendered views and captions, paired coarse and detailed meshes, and annotated assemblies. \textbf{Middle:} We sample semantic and spatial references and select target and context blocks. \textbf{Bottom:} Each column pairs a representative input with the geometry used to supervise $G_\Omega$. For completion and outpainting, amber marks the target and teal the clean context. The white mask selects the lid for independent generation.}
  \label{fig:training_supervision}
\end{figure}

Our target-domain formulation allows a single asset to supervise multiple tasks across scales.
We construct examples for five tasks: \emph{whole-shape generation}, \emph{detail refinement}, \emph{shape completion}, \emph{spatial outpainting}, and \emph{reference-guided part generation}.
We curate meshes and candidate regions offline. At training time, we select active blocks under a sampled token budget, partition them into target and context, and evaluate $G_\Omega$ directly from the target mesh (\cref{fig:training_supervision}).

\paragraph{Asset curation and geometric supervision.}
Following \textsc{Trellis.2}~\cite{xiang2025trellis2}, we curate $941{,}275$ assets from Objaverse-XL, ABO, HSSD, and TexVerse~\cite{deitke2024objaversexl,collins2022abo,khanna2024hssd,zhang2025texverse}, filtering for visual quality, valid multi-view renders, and mesh complexity.
Artist-authored assets often encode fine relief such as scales, seams, and engravings in tangent-space normal maps over coarse meshes.
Supervision from the meshes alone thus omits much of the detail visible in rendered images.
To recover this geometry, we develop an automated unbaking procedure that subdivides UV-mapped meshes and integrates normal-map gradients into vertex displacements, yielding $53{,}940$ detailed meshes paired with their low-poly originals.

For part generation, we curate $72{,}024$ assemblies with $973{,}026$ annotated components from PartVerse-XL, PartNeXt, 3DCoMPaT++, and PartVerse~\cite{ding2025fullpart,wang2025partnext,slim20253dcompatpp,dong2025copart}.
We preserve each part's scale and pose in the assembly frame.

\begin{samepage}
\paragraph{Target domain and context sampling.}
Uniform sampling over a surface can favor large, nearly planar regions over small, intricate structures.
We therefore anchor axis-aligned cubes and free-form capsule chains at visible surface points and rank them by multi-scale normal variation, depth-plane residuals, and surface coverage across viewpoints.
\par
\end{samepage}

\begingroup
\clubpenalty=10000
For \emph{whole-shape generation}, $\Omega$ spans the full coarse volume or a narrow shell around the entire surface at finer resolutions.
For \emph{detail refinement}, points sampled from the coarse proxy guide prediction of the detailed field over either the entire surface or a local region. In the latter case, the proxy also supplies a halo of clean context.
\par\endgroup

For \emph{shape completion}, we withhold a cube or capsule chain and expose either the entire remaining shape as \emph{global context} or a surrounding halo as \emph{local context}.
At inference, we reuse this supervision for editing by replacing the original view with one depicting the desired change.
For \emph{spatial outpainting}, we sample a cube within the asset and retain \emph{partial context} along each face independently with probability $0.5$, covering all $64$ boundary configurations.
For \emph{reference-guided part generation}, the host point cloud guides synthesis of the isolated component within its bounding box or the full assembly volume, with $\Omega_{\text{ctx}}=\varnothing$.

\paragraph{Multimodal conditioning.}
For \emph{semantic conditioning}, we sample text descriptions, single- or multi-view RGB images, and geometry renders.
We supplement global views with close-ups of regions exhibiting high surface-normal variation. For localized tasks, we crop each view around the projection of $\Omega$.
Clay and MatCap renders reveal surface relief independently of texture~\cite{ye2025hi3dgen}, while selection masks and isolated part crops identify individual components within assemblies.

For \emph{spatial conditioning}, we anchor image features at 3D surface positions and construct point clouds with varying coverage.
We sample complete surfaces directly from meshes and unproject multi-view or single-view depth maps to obtain outer shells or partial observations, respectively.
We perturb image anchors and surface samples to simulate imperfect camera estimates, noisy observations, and coarse geometric proxies.
For global tasks, we jointly rotate the target geometry and spatial cues about the vertical axis while keeping semantic views fixed, encouraging the model to disentangle content from spatial alignment.
\Cref{app:data} details the data curation and conditioning randomization procedures.

\subsection{Progressive Multi-Task Training}
\label{sec:training}

We first learn a cross-scale geometric prior from whole shapes, then extend it to local generation and editing under varying spatial constraints.

\paragraph{Progressive curriculum.}
For the first $460\text{K}$ steps, we train exclusively on single-image whole-shape generation across resolutions from $128^3$ to $2048^3$.
During continued training, we activate all three conditioning pathways and jointly optimize the five tasks for another $240\text{K}$ steps.
Whole-shape generation accounts for $60\%$ of samples, with $10\%$ each for detail refinement, completion, outpainting, and part generation (\cref{fig:data_corpus}).

\paragraph{Conditioning dropout.}
For each task, we sample the conditioning combinations shown in the outer ring of \cref{fig:data_corpus}.
We apply dropout to the semantic and spatial streams, retaining both, either one, or neither, while keeping the sampled geometric context intact (\cref{sec:curriculum}).
For part generation, every conditional example retains the selector and host point cloud to identify and locate the component.

Varying these cues and the extent of clean context teaches the same model to synthesize whole shapes from semantic references alone or to extend and refine existing geometry under spatial constraints.

\noindent\begin{minipage}[c]{0.54\linewidth}
\paragraph{Dynamic resolution sampling.}
In both stages, we train the same network to model global structure and fine surface detail under a fixed per-GPU token budget.
Dense examples expose the entire volume to the model: a $128^3$ grid requires just $8^3$ macro-blocks.
Narrow-band examples concentrate the available tokens in a surface shell one or two blocks thick, allowing us to train at much finer resolutions.

We sample a budget of $512$ to $16{,}384$ macro-block tokens per example.
Since the shell size depends on shape complexity, we use binary search over resolutions from $128^3$ to $2048^3$ to match the active block count to this budget.
We pack the resulting examples into batches of up to $16{,}384$ tokens per training GPU per micro-step.

\paragraph{Training configuration.}
We distribute training across $16$ NVIDIA B200 GPUs using an asynchronous producer--consumer architecture.
Four GPUs render views, evaluate displacement fields via bounding volume hierarchy queries, and extract frozen multimodal features online.
The remaining twelve optimize the model in \texttt{bfloat16} mixed precision with AdamW~\cite{loshchilov2019adamw} at a constant learning rate of $10^{-4}$, accumulating gradients over five micro-steps per update.
We maintain an exponential moving average (EMA) of the model weights with decay $0.9999$.
All benchmarks, analyses, and agentic workflows use the same EMA checkpoint after $700\text{K}$ steps.
\end{minipage}\hfill
\begin{minipage}[c]{0.43\linewidth}
  \captionsetup{type=figure}
  \centering
  \includegraphics[width=\linewidth]{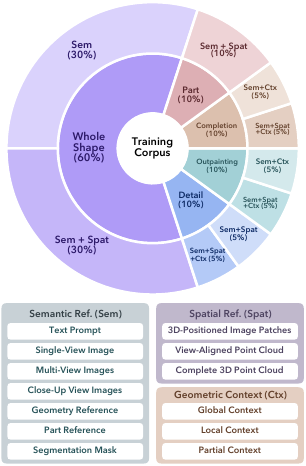}
  \caption{\textbf{Multi-task training corpus.} Task frequencies (inner ring), conditioning combinations before dropout (outer ring), and inputs by modality (bottom) during continued training.}
  \label{fig:data_corpus}
\end{minipage}

\FloatBarrier
\section{Designing 3D Generation Workflows}
\label{sec:inference}
We first build a high-resolution image-to-3D pipeline with \method and compare it with systems specialized for this task.
We then use the same checkpoint for local editing, scene extension, and standalone part generation.

\subsection{High-Resolution Image-to-3D Generation}
\label{sec:pipeline}
Downsampling a photograph obscures fine structures, while isolated crops lose their spatial context.
Our four-stage pipeline uses a global draft and its estimated camera to select local crops for two stages of refinement (\cref{fig:image_workflow}).

\begin{figure}[!ht]
  \centering
  \includegraphics[width=\textwidth]{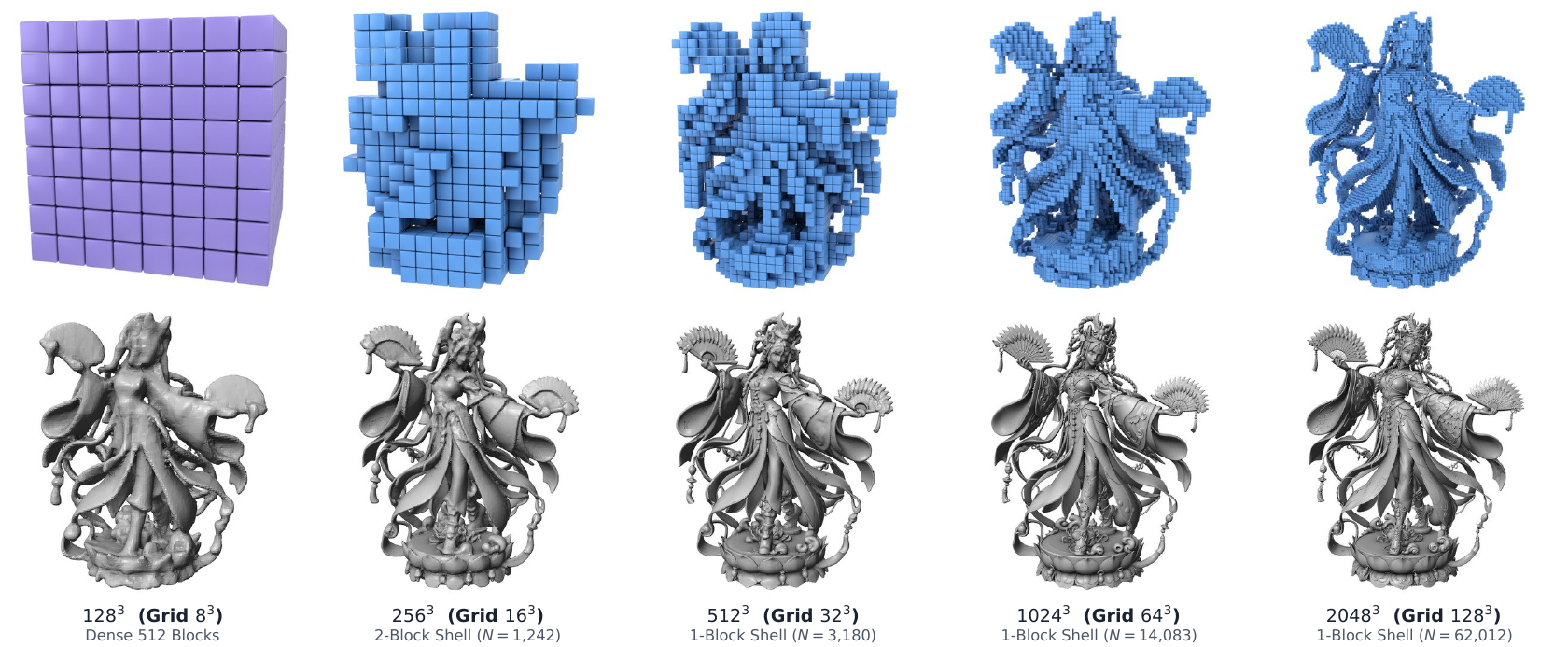}
  \caption{\textbf{Coarse-to-fine image-to-3D generation.} Active blocks (top) and generated surfaces (bottom) from $128^3$ to $2048^3$. Each surface determines the active blocks at the next resolution.}
  \label{fig:omega_cascade}
\end{figure}

\paragraph{Coarse-to-fine generation.}
We apply the same model at successively finer resolutions (\cref{fig:omega_cascade}).
The surface predicted at each scale determines the next target domain $\Omega$, while the field within it is initialized from fresh Gaussian noise.
We decode displacements near the predicted surface and activate the blocks containing their endpoints on the next grid.
At $256^3$, we expand this support by half a block to allow thin structures to shift. From $512^3$ onward, we retain only blocks containing the projected endpoints.

\begin{samepage}
\paragraph{Stages 1 and 2: Global generation and camera recovery.}
We segment and center the foreground, then generate a draft with global self-attention over all $8^3$ blocks at $128^3$ and over surface shells at $256^3$ and $512^3$.
We recover camera pose and focal length from the 3D--2D correspondences that emerge in semantic cross-attention on this draft (\cref{sec:camera}).
\par
\end{samepage}

\paragraph{Stages 3 and 4: Image-aligned refinement.}
At $1024^3$ and $2048^3$, we partition the surface shell into disjoint $32^3$-block windows.
We compose the recovered projection with the inverse crop transform to project each occupied window into the original image.
We append the resulting aspect-preserving crop to the global view in $\mathcal{C}_{\text{sem}}$.
The same window size covers a smaller physical region at $2048^3$, yielding tighter crops of individual structures.
Throughout this pipeline, the coarse geometry determines the target domain and guides crop selection, but we supply neither coarse points nor clean field values to the denoiser ($\mathcal C_{\rm spat}=\mathcal C_{\rm geom}=\varnothing$).

\paragraph{Windowed sampling.}
We use $12$--$25$ Euler steps per resolution with classifier-free and layer-$4$ Internal Guidance (\cref{sec:sampling,sec:support_updates}).
At the two finest scales, windows read a $16$-block halo synchronously and write to disjoint blocks, so their order does not matter.
Only conditional inputs vary by crop, so windows share one unconditional pass per step.
Sparse Marching Cubes and vertex projection yield the final mesh (\cref{app:field}).

\FloatBarrier
\subsection{Image-to-3D Evaluation}
\label{sec:experiments}

We evaluate the four-stage pipeline in \cref{sec:pipeline} on $210$ single-image generation cases spanning $14$ thematic domains.
For every case, we generate a $2048^3$ shape with the same $700\text{K}$-step EMA checkpoint, using only the source RGB image and crops drawn from it.

\subsubsection{Benchmark and Evaluation Protocols}
\label{sec:eval_protocols}

We run four latent-space baselines at their maximum supported capacities: $1536^3$ for \textsc{Trellis.2}~\cite{xiang2025trellis2}, Pixal3D~\cite{li2026pixal3d}, and Hi3D~1.0~\cite{hi3d2026hi3d1,li2025sparc3d}, and $32{,}768$ latent tokens for UltraShape~\cite{jia2025ultrashape}.

We evaluate geometry through three complementary protocols: automated metrics, multimodal assessment of four rendered views, and a pairwise human preference study (\cref{sec:human_study}).
We measure global image--shape alignment with ULIP-2~\cite{xue2024ulip2} and Uni3D~\cite{zhou2023uni3d}, local image fidelity with DINO-align, and the coverage and directional organization of surface detail with the normal-map metrics $A_{b8}$ and $DQ_{b8}$, respectively.

For global alignment, we sample points from predicted surface endpoints for \method and from triangle meshes for the baselines. All other comparisons use extracted meshes.
The judge rates structure, richness, and cleanliness without the reference, then fidelity with it (\cref{tab:llm_rubric}). \Cref{app:eval} provides the evaluation details.

\subsubsection{Qualitative Comparisons}
\label{sec:exp_image23d}

\begin{figure}[!htbp]
  \centering
  \includegraphics[width=\textwidth]{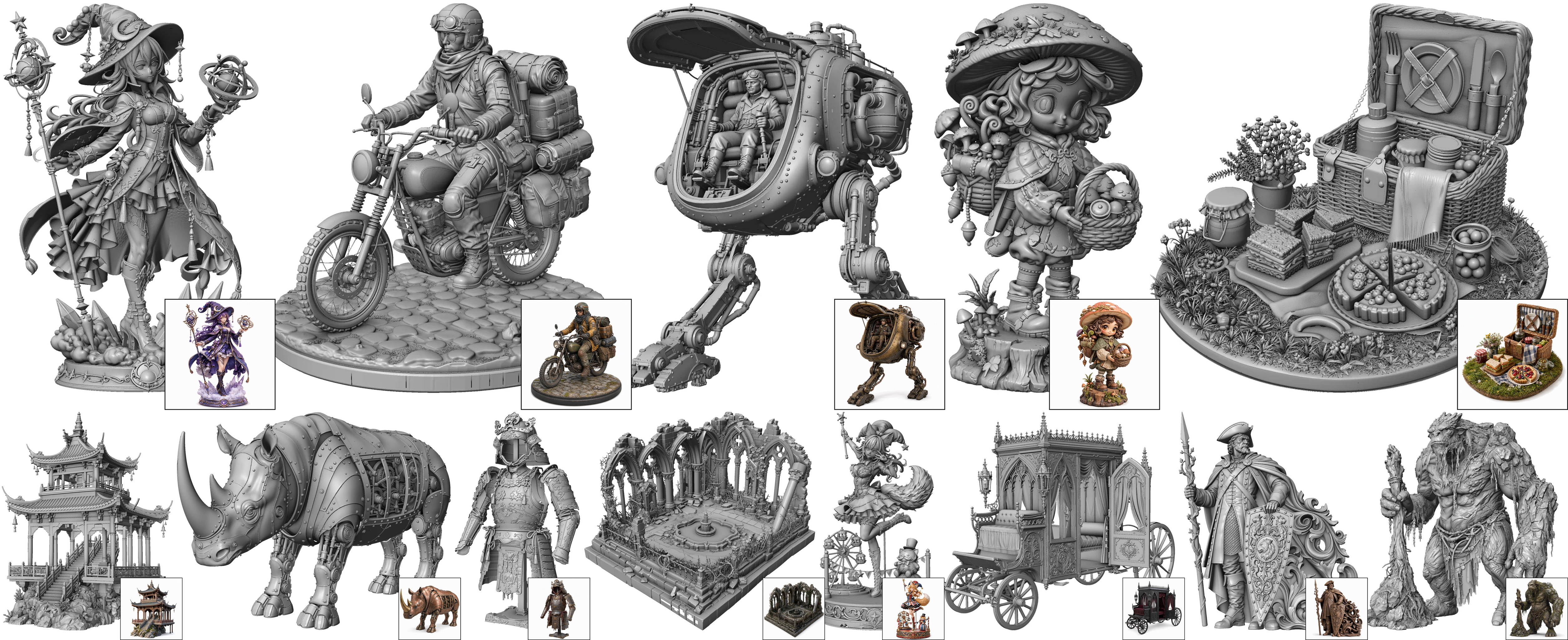}
  \caption{\textbf{Single-image 3D generation at $2048^3$.} Each rendering shows a mesh generated by \method from the RGB image in the inset.}
  \label{fig:generation_showcase}
\end{figure}

\begin{figure}[!htb]
  \centering
  \includegraphics[width=\textwidth]{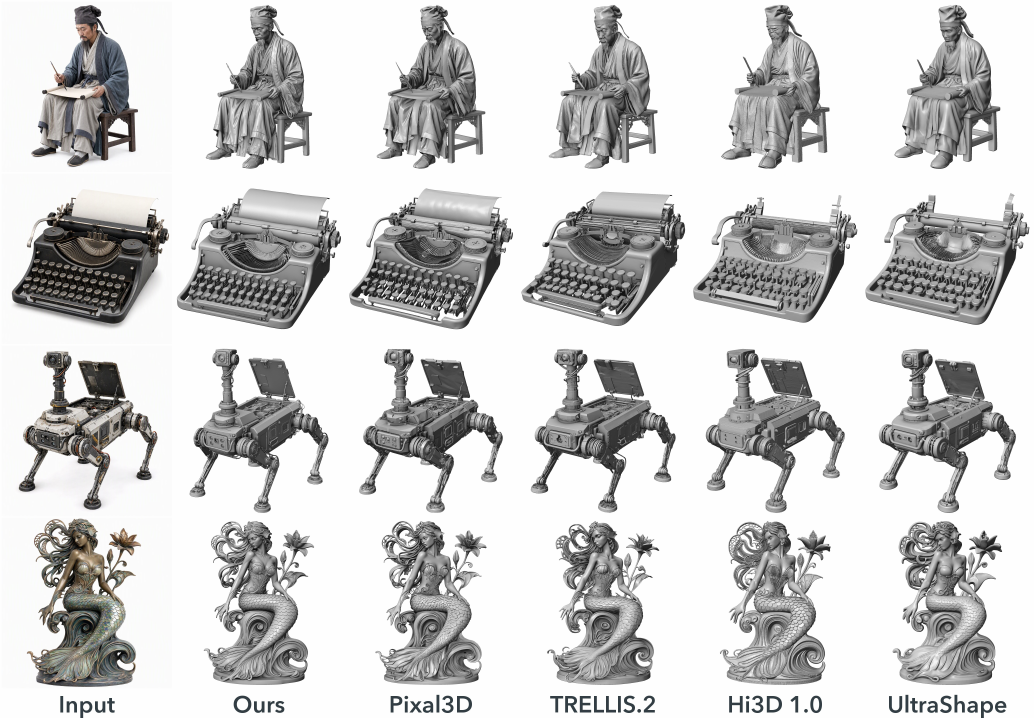}
  \caption{\textbf{Image-to-3D comparison.} Each row shows the input image followed by front views of meshes generated by \method, Pixal3D, \textsc{Trellis.2}, Hi3D 1.0, and UltraShape.}
  \label{fig:generation_comparison}
\end{figure}

\Cref{fig:generation_showcase} shows fine structures such as motorcycle spokes and temple railings.
In \cref{fig:generation_comparison}, \method preserves the rows of typewriter keys and the contours of the mermaid's tail. \Cref{fig:more_our_results,fig:more_comparison} show additional results and comparisons.

\FloatBarrier
\subsubsection{Quantitative Comparisons}
\label{sec:quantitative}

\begin{table}[!htbp]
  \centering
  \footnotesize
  \setlength{\tabcolsep}{6pt}
  \begin{tabular}{@{}lccccc@{}}
    \toprule
    \textbf{Method} & $\text{ULIP-2} \uparrow$ & $\text{Uni3D} \uparrow$ & $\text{DINO-align} \uparrow$ & $A_{b8}$ (\%) & $DQ_{b8}$ (\%) $\uparrow$ \\
    \midrule
    \textsc{Trellis.2}~\cite{xiang2025trellis2} & \underline{0.417294} & \textbf{0.370709} & 0.671894 & 88.864 & \underline{38.662} \\
    Pixal3D~\cite{li2026pixal3d} & 0.408312 & 0.361227 & \underline{0.699599} & \textbf{91.534} & 37.523 \\
    Hi3D 1.0~\cite{hi3d2026hi3d1,li2025sparc3d} & 0.407827 & 0.358980 & 0.628232 & 88.862 & 31.667 \\
    UltraShape~\cite{jia2025ultrashape} & 0.404217 & 0.357518 & 0.587232 & 84.688 & 34.218 \\
    \textbf{\textsc{Trellis.3}} & \textbf{0.417681} & \underline{0.368503} & \textbf{0.704387} & \underline{89.736} & \textbf{39.759} \\
    \bottomrule
  \end{tabular}
  \caption{\textbf{Automated image-to-3D evaluation on 210 cases.} Bold and underline mark the highest and second-highest means.}
  \label{tab:quant_comp}
\end{table}

\begin{table}[!htbp]
  \centering
  \footnotesize
  \setlength{\tabcolsep}{6pt}
  \begin{tabular}{@{}lcccc@{}}
    \toprule
    \textbf{Method} & \textbf{Structure ($S$) $\uparrow$} & \textbf{Fidelity ($F$) $\uparrow$} & \textbf{Richness ($R$) $\uparrow$} & \textbf{Cleanliness ($C$) $\uparrow$} \\
    \midrule
    \textsc{Trellis.2}~\cite{xiang2025trellis2} & 4.048 & 3.733 & 4.252 & 3.062 \\
    Pixal3D~\cite{li2026pixal3d} & 3.967 & \underline{3.914} & \underline{4.367} & 3.067 \\
    Hi3D 1.0~\cite{hi3d2026hi3d1,li2025sparc3d} & \underline{4.590} & 3.281 & 4.233 & \underline{3.695} \\
    UltraShape~\cite{jia2025ultrashape} & 4.186 & 3.095 & 3.557 & 3.552 \\
    \textbf{\textsc{Trellis.3}} & \textbf{4.762} & \textbf{4.010} & \textbf{4.814} & \textbf{4.081} \\
    \bottomrule
  \end{tabular}
  \caption{\textbf{Multimodal geometry ratings.} Mean ordinal scores ($1$--$5$) across $210$ cases. \Cref{app:eval} documents variations in the judging protocol.}
  \label{tab:llm_geometry}
\end{table}

As shown in \cref{tab:quant_comp}, \method achieves competitive global alignment, ranking first on ULIP-2 and second on Uni3D, while attaining the highest local image alignment (DINO-align).
The two normal-map metrics distinguish the extent of high-frequency variation from its spatial organization.
Pixal3D achieves the highest detail coverage ($A_{b8}=91.5\%$), followed by \method ($89.7\%$). Our method achieves the highest directional organization ($DQ_{b8}=39.8\%$), consistent with the well-defined contours in \cref{fig:generation_comparison}.

The four-view multimodal assessment corroborates this distinction (\cref{tab:llm_geometry}).
\method ranks first on all four criteria, with the largest margins over the runner-up in organized detail richness ($4.81$ vs.\ $4.37$) and surface cleanliness ($4.08$ vs.\ $3.70$).

\FloatBarrier
\subsubsection{Human Preference Study}
\label{sec:human_study}

Each of $14$ questionnaires covered $50$ distinct cases. In each trial, raters saw the reference image and four views of our result and one randomly selected baseline in clay and normal shading.
We randomized the left--right order and asked raters to select the better geometry or a tie.

\begin{figure}[!htbp]
  \centering
  \includegraphics[width=0.62\textwidth]{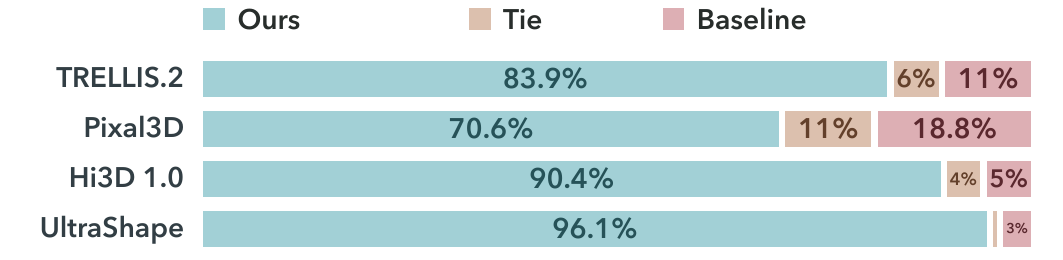}
  \caption{\textbf{Pairwise human preference rates.} Each bar shows the shares of wins, ties, and losses for \method against one baseline, with ties included in the denominator.}
  \label{fig:user_study}
\end{figure}

\begin{samepage}
Raters preferred \method over every baseline, with preference rates ranging from $70.6\%$ against Pixal3D to $96.1\%$ against UltraShape (\cref{fig:user_study,tab:user_study_details}).
Overall, \method won $599$ of $700$ comparisons ($85.6\%$), with $66$ losses and $35$ ties.

Together, these results show that a model trained across diverse geometric operations can achieve leading single-image generation quality when paired with an image-aligned coarse-to-fine pipeline.
\par
\end{samepage}

\FloatBarrier

\subsection{Localized 3D Generation and Editing}
\label{sec:exp_subtasks}

Local editing and outpainting require new geometry to join an existing surface, whereas a standalone part must retain its own surface even where it touches the host.
This distinction determines how we condition the model on the existing geometry.

\begin{figure}[!htbp]
  \centering
  \includegraphics[trim=0 0 0 339bp,clip,width=\textwidth]{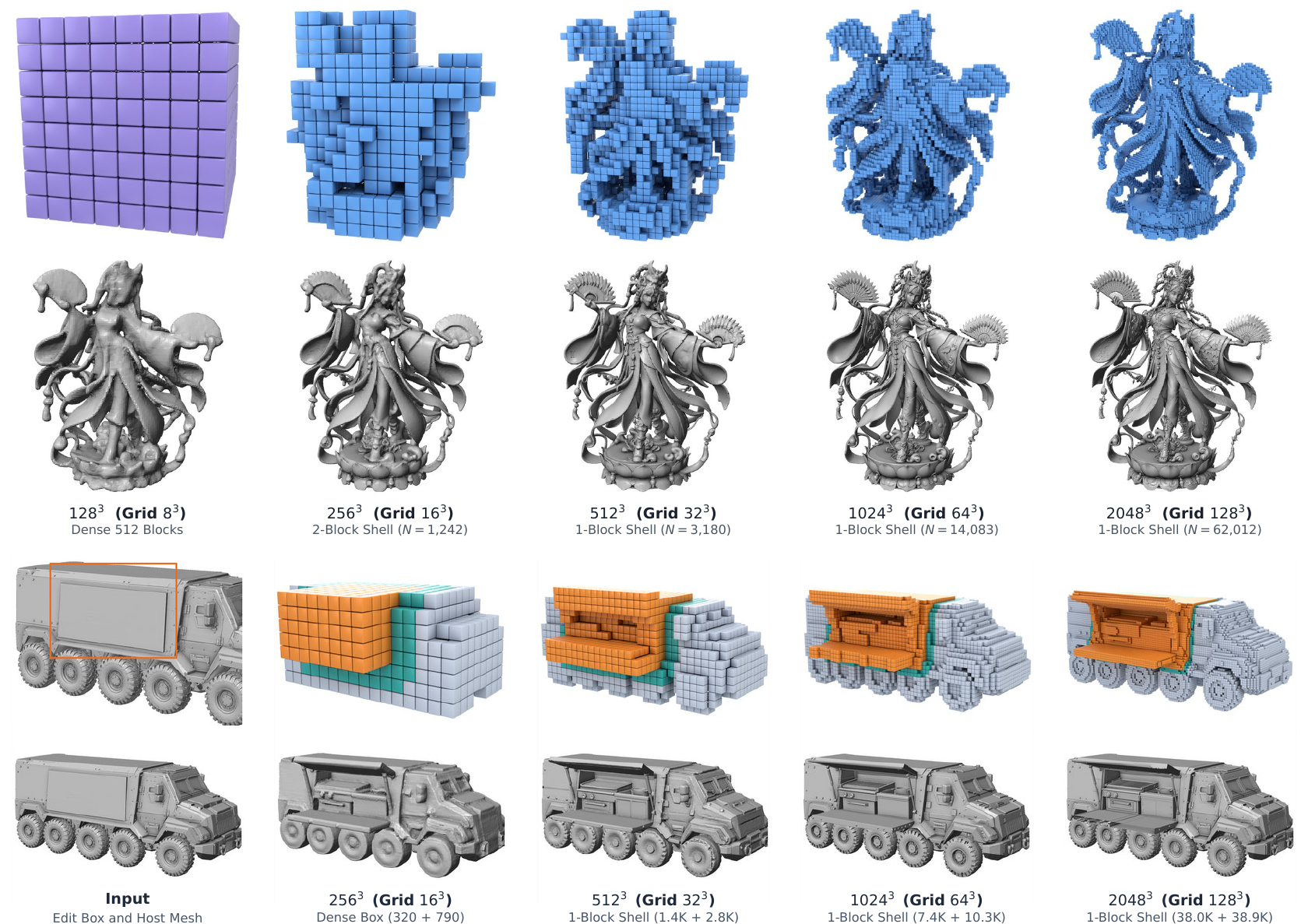}
  \caption{\textbf{Coarse-to-fine local editing.} The input edit box and host mesh (left) are followed by the block layout and edited geometry at each resolution. Counts give target (amber) plus clean context (teal) blocks; the gray exterior stays fixed.}
  \label{fig:local_cascade}
\end{figure}

\paragraph{Context-coupled generation.}
A structural edit may require new geometry well beyond the original surface shell.
To convert the truck in \cref{fig:local_cascade} into a food truck, we clear the cargo box and densely sample the edit region at $256^3$.
At each finer scale, we construct the shell from the newly predicted surface alone and restrict it to the edit box. Adjacent host blocks provide clean context so that the new surface joins the existing geometry at the boundary.
At the host resolution, we write the generated field back into the cleared region, leaving all exterior field values unchanged (\cref{eq:write}).

\FloatBarrier
\begin{figure}[!htbp]
  \centering
  \includegraphics[width=\textwidth]{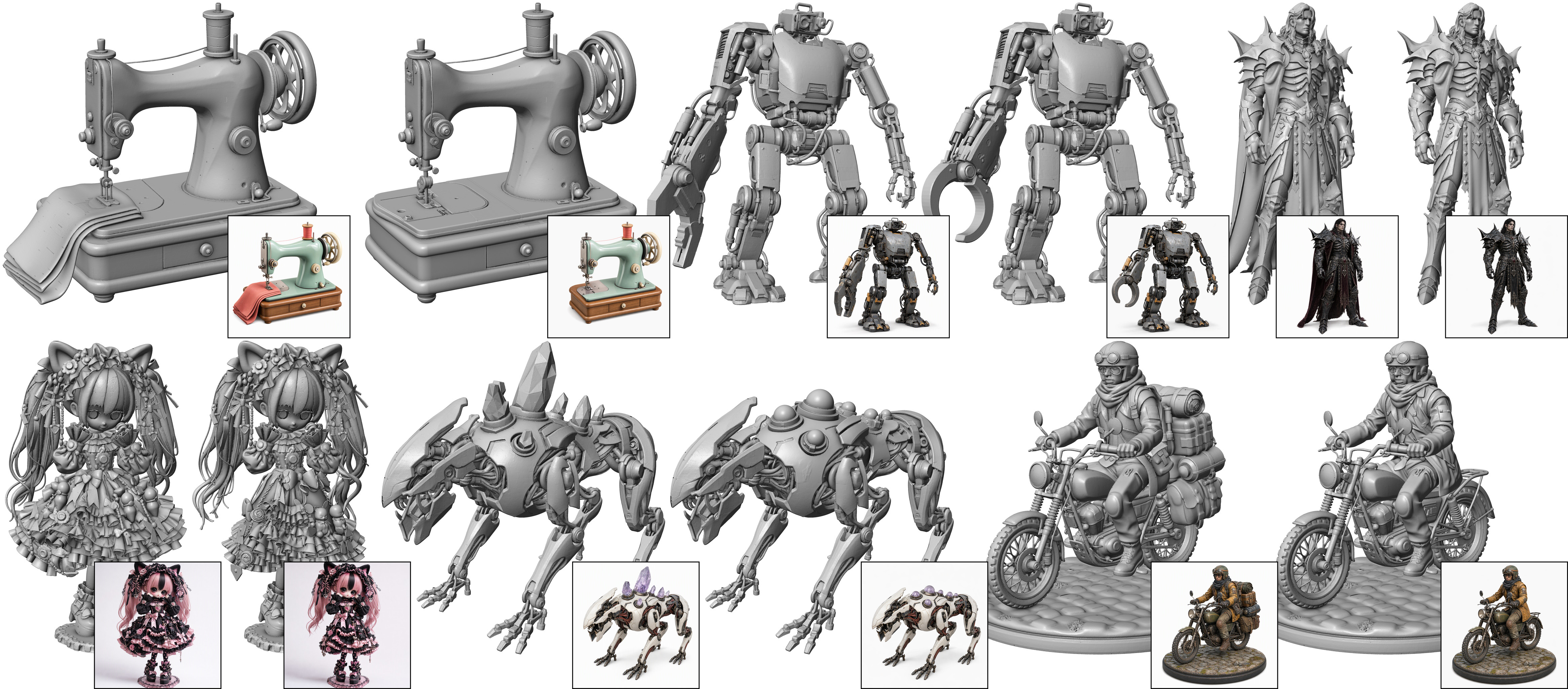}
  \caption{\textbf{Reference-guided local 3D editing.} Each pair shows the original geometry (left) and the edited result (right). Insets show the corresponding reference images.}
  \label{fig:local_editing_examples}
\end{figure}

An edited reference view specifies what should replace the cleared geometry (\cref{fig:local_editing_examples}).
Removing the cloth from the sewing machine, for example, requires completing the previously occluded baseplate. The surrounding surface constrains the continuation of the baseplate, while the reference shows which features to restore.
The same procedure reshapes the robot's grippers, flares the dancer's skirt, and replaces the quadruped's dorsal spire with a dome.

\begin{samepage}
For spatial outpainting, we generate an adjacent tile from a dense $128^3$ grid, using slabs of clean blocks along shared faces as fixed context.
Each completed tile can guide the next, allowing the scene to grow beyond a single generation volume, as in the urban district in \cref{sec:wf_scene}.
\par
\end{samepage}

\begin{figure}[!htbp]
  \centering
  \includegraphics[width=\textwidth]{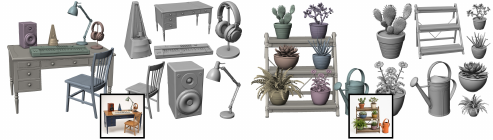}
  \caption{\textbf{Reference-guided part generation.} Each example shows the color-coded assembly in world coordinates (left) and the individual parts (right).}
  \label{fig:reference_guided_parts}
\end{figure}

\begin{samepage}
\paragraph{Reference-guided part generation.}
A standalone part needs its own surface even where it touches the host.
We identify the component with a mask or part reference and supply the host point cloud through $\mathcal C_{\rm spat}$ to guide its scale and pose.
Leaving $\mathcal C_{\rm geom}=\varnothing$ frees the model to complete the occluded contact surfaces. The resulting parts can be viewed independently or assembled in place without external stitching (\cref{fig:reference_guided_parts}).
\par
\end{samepage}

\FloatBarrier
\section{Agentic 3D Generation}
\label{sec:workflows}

In \cref{sec:inference}, we chose how to reuse intermediate geometry and which observations to supply at each scale.
Here a vision--language model (VLM) makes these decisions in a closed \emph{generate--inspect--modify} loop with the same \method checkpoint.
Guided by the user's goal and rendered views, the agent selects a target domain, resolution, and conditions for \cref{eq:unified_operator}.
It can edit or upsample images, segment components, or derive spatial cues from depth estimation and multi-view reconstruction.

\subsection{Ultra-High-Resolution Asset Generation}
\label{sec:wf_qianfo}

\begin{figure}[!htbp]
  \centering
  \includegraphics[width=\textwidth]{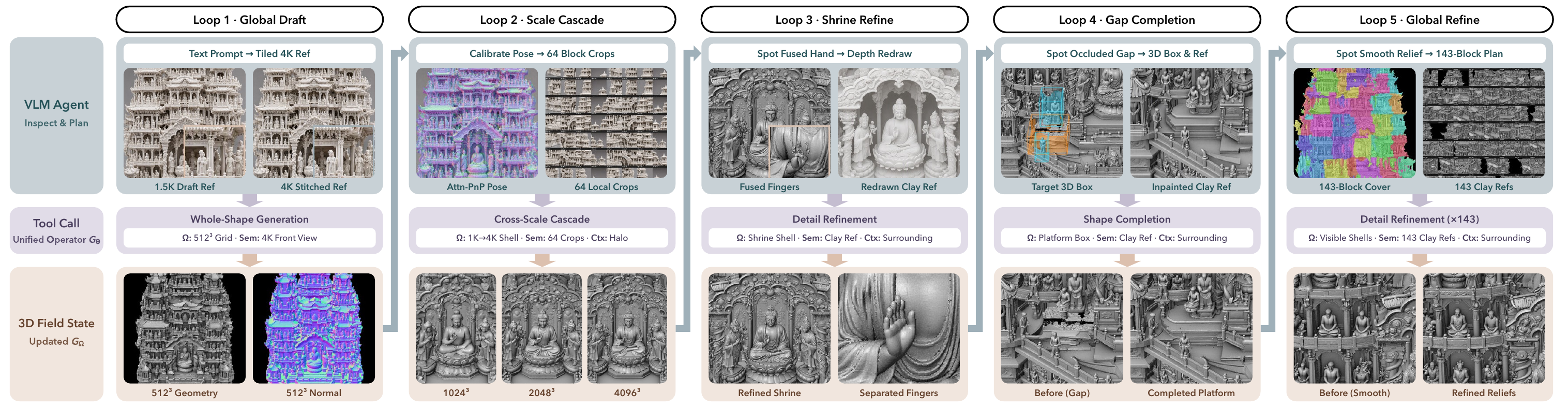}
  \caption{\textbf{Closed-loop carving of a $4096^3$ Thousand-Buddha cliff stele.} After generating the monument, the agent revises the shrine, completes a missing platform, and refines visible reliefs.}
  \label{fig:qianfo_loop}
\end{figure}

\begin{figure}[!htbp]
  \centering
  \includegraphics[width=0.94\linewidth,trim=0 0 0 10bp,clip]{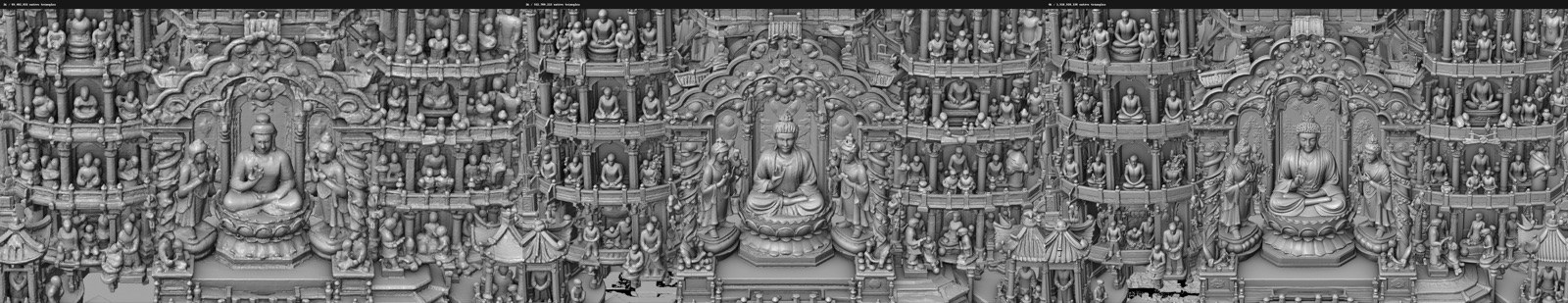}\par
  \vspace{2pt}
  \includegraphics[width=0.94\linewidth,trim=0 0 0 18bp,clip]{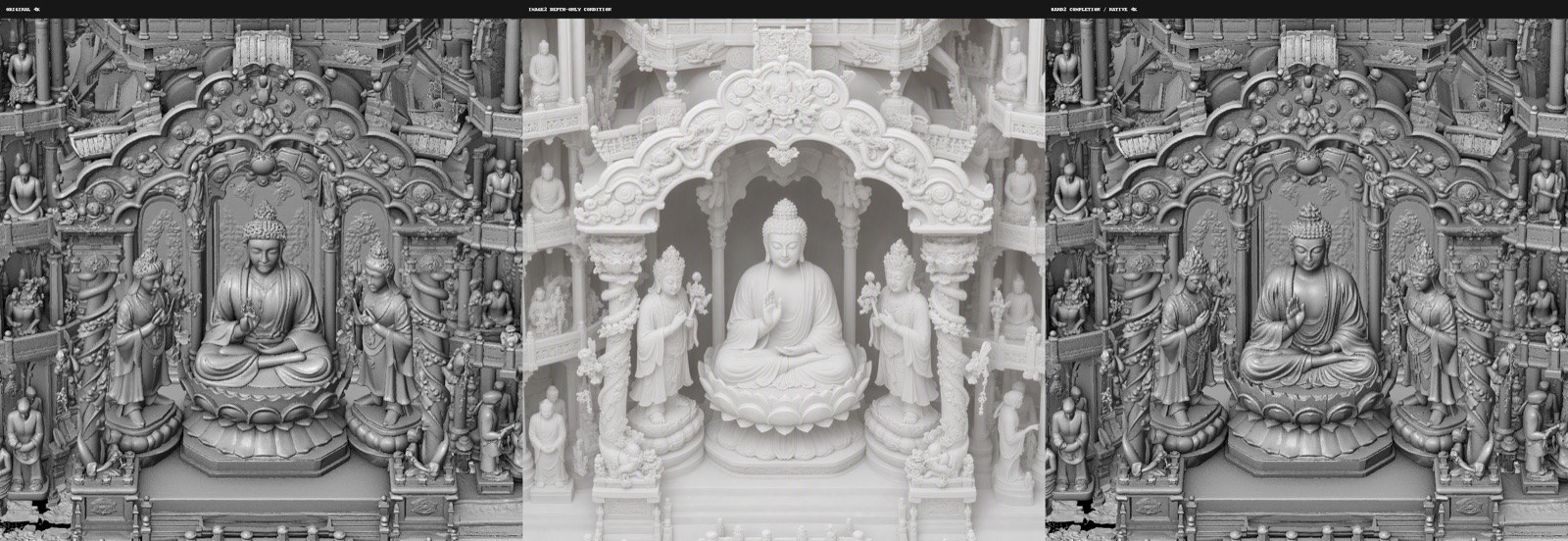}
  \caption{\textbf{Main shrine.} Top: geometry at $1024^3$, $2048^3$, and $4096^3$. Bottom: the full shrine before refinement, the depth-guided 2D reference, and the locally refined shrine.}
  \label{fig:shrine_detail}
\end{figure}

To carve the Thousand-Buddha stele (\cref{fig:teaser}), the agent synthesizes a tiled 4K front view from text. It calibrates the camera on a $512^3$ draft and uses aligned crops to extend the cascade of \cref{sec:pipeline} to $4096^3$.
Finer grids resolve individual niches, but the central Buddha's fingers remain fused (\cref{fig:qianfo_loop}, Loop~3). The agent uses a depth rendering to preserve the pose while redrawing the hands in a new clay reference, then regenerates the shrine locally. \Cref{fig:shrine_detail} compares the shrine across resolutions and shows the result of this local refinement.
To fill a self-occluded gap on the left terrace, it instead marks a 3D box around the missing platform. Finally, it uses visibility from multiple cameras to select peripheral reliefs for refinement.

\FloatBarrier
\subsection{Large-Scale Scene Generation}
\label{sec:wf_scene}

To generate scenes larger than a single volume, the agent can refine several volumes jointly or generate them sequentially, using completed neighbors as context.
We refer to each such volume as a \emph{scene tile} to distinguish it from a $16^3$-voxel macro-block.

\begin{figure}[!htbp]
  \centering
  \includegraphics[width=\textwidth]{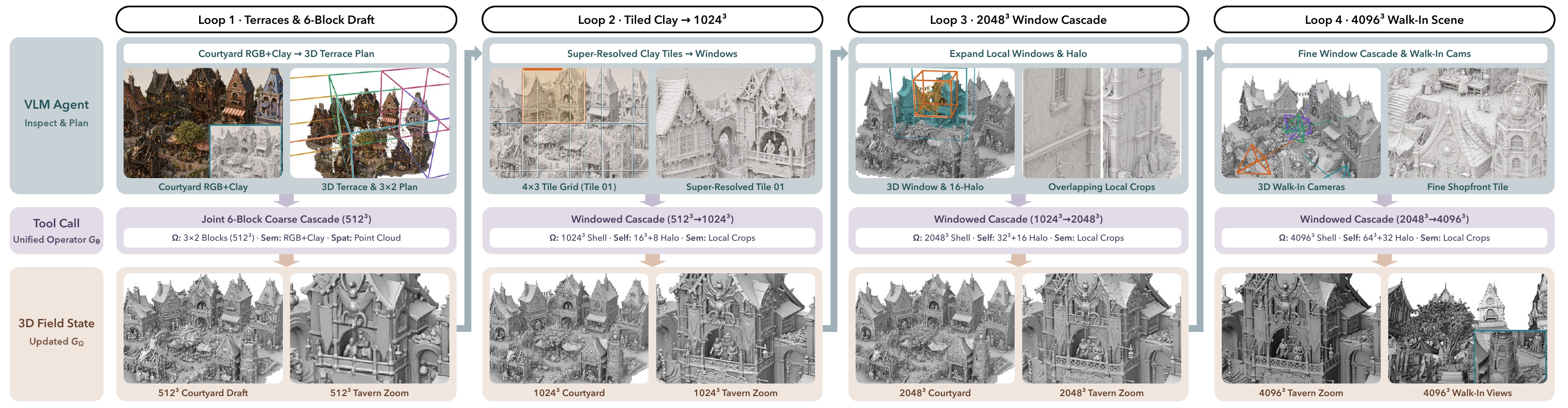}
  \caption{\textbf{Joint generation of the \emph{Medieval Fantasy Market Square}.} A shared $512^3$-per-tile draft establishes the layout. Local windows then track the same storefronts across three finer scales.}
  \label{fig:market_loop}
\end{figure}

\paragraph{Refining a shared layout.}
For the \emph{Medieval Fantasy Market Square} (\cref{fig:market_loop}), the agent estimates a point cloud from the courtyard view with MoGe-3~\cite{kong2026moge3} and aligns the stepped terraces.
It arranges six tiles in a $3\times2$ grid and generates a joint draft at $512^3$ per tile using global self-attention.
To recover street-level detail, the agent divides the clay reference into a $4\times3$ grid of crops and applies 2D super-resolution.
Overlapping views then guide refinement at $1024^3$, $2048^3$, and $4096^3$ per tile.
Unlike the fixed windows in \cref{sec:pipeline}, the windows here grow from $16$ to $32$ to $64$ macro-blocks per side, each with a half-window halo, so that they cover the same physical region at every scale.

\begin{figure}[!htbp]
  \centering
  \includegraphics[width=\textwidth]{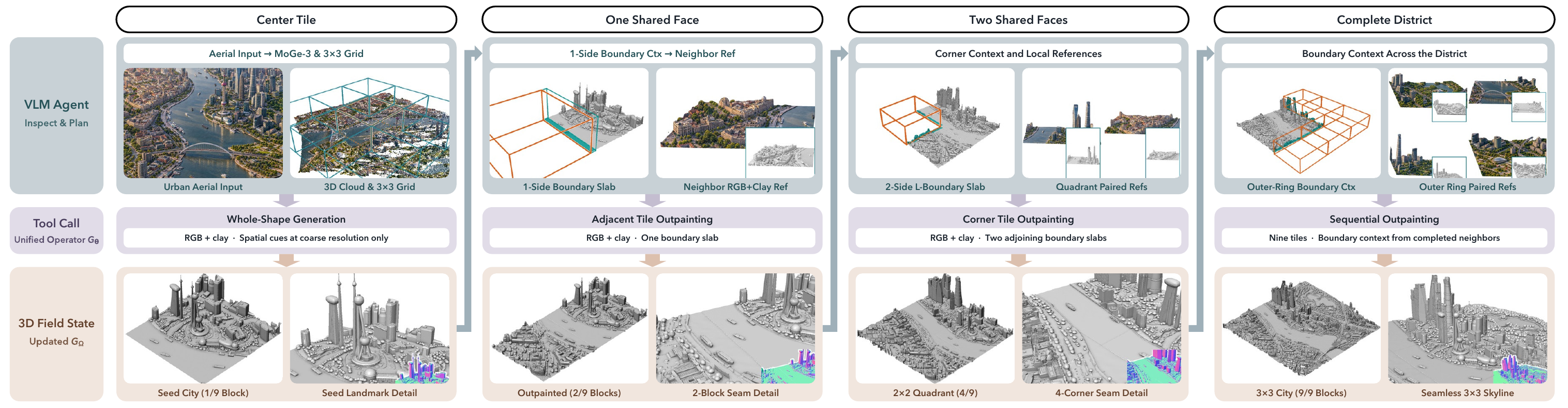}
  \caption{\textbf{Spatial outpainting of an urban district.} The panels show subsets of one, two, four, and nine $1024^3$ tiles to illustrate how the available boundary context changes from a single face to two adjoining faces.}
  \label{fig:outpaint_loop}
\end{figure}

\FloatBarrier
\begin{samepage}
\paragraph{Expanding a seed tile.}
For the aerial city view (\cref{fig:outpaint_loop}), the agent aligns a MoGe-3 point cloud to the ground plane and plans a $3\times3$ grid.
At the two finest scales, generation proceeds from the center to its four immediate neighbors and then to the corners.
Each immediate neighbor receives a slab of clean geometry from the center, whereas each corner receives two slabs forming an L.
The coarse layout uses spatial cues from depth. At $512^3$ and $1024^3$, paired RGB and clay views guide each tile without additional spatial features, while the boundary slabs guide the continuation of roads and building podiums.
\par
\end{samepage}

\FloatBarrier
\subsection{Reference-Guided Part Decomposition}
\label{sec:wf_part}

\begin{figure}[!htbp]
  \centering
  \includegraphics[width=\textwidth]{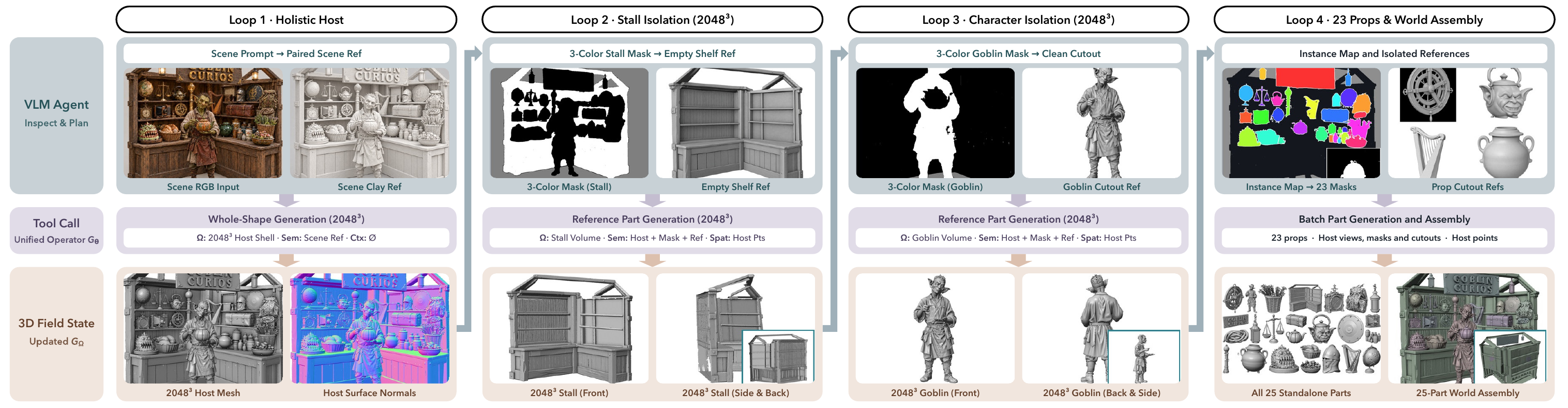}
  \caption{\textbf{Whole-to-part decomposition of the \emph{Goblin Curio Shop}.} The agent generates the stall and merchant at $2048^3$ and processes $23$ props in a batch. The final assembly uses $22$ props at $1024^3$ and retains the jars from the $256^3$ stage.}
  \label{fig:part_loop}
\end{figure}

Cutting the \emph{Goblin Curio Shop} along visible silhouettes would leave holes behind occluding objects. Instead, the agent generates a $2048^3$ host and identifies $25$ components using image segmentation and editing tools (\cref{fig:part_loop}).

For each component, it pairs a registered mask (white for the target, black for the rest of the host, gray for the background) with an isolated reference in $\mathcal C_{\rm sem}$. For example, it removes the merchandise from the reference to reveal the empty shelves of the stall.

All calls share the host point cloud in $\mathcal C_{\rm spat}$ but omit clean context, allowing the model to generate occluded back and interior surfaces independently.
The parts reassemble in the host coordinate frame without a separate registration step (\cref{fig:part_loop,fig:part_gallery}).

\clearpage
\subsection{Multi-Turn General Editing}
\label{sec:wf_edit}

\begin{figure}[!htbp]
  \centering
  \includegraphics[width=\textwidth]{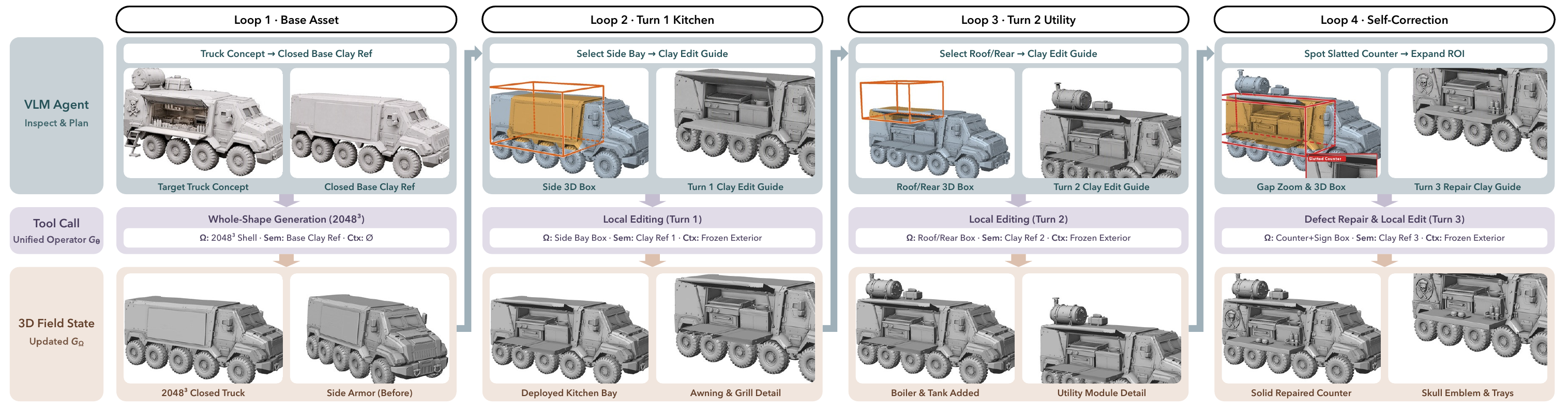}\par
  \vspace{3pt}
  \includegraphics[width=\textwidth]{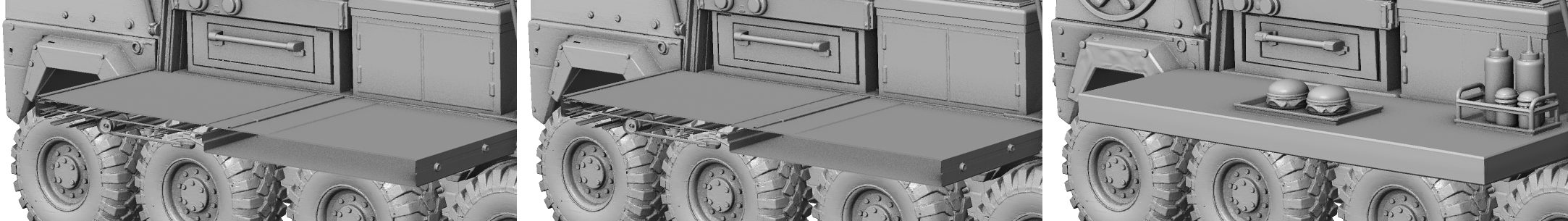}
  \caption{\textbf{Multi-turn editing and self-correction on an armored food truck ($2048^3$).} Bottom: matched views of the counter after each edit. The gap introduced in Loop~2 persists through the rooftop edit in Loop~3. Loop~4 replaces the broken slab with a continuous counter.}
  \label{fig:multiturn_loop}
\end{figure}

\begin{figure}[!htbp]
  \centering
  \includegraphics[width=\textwidth]{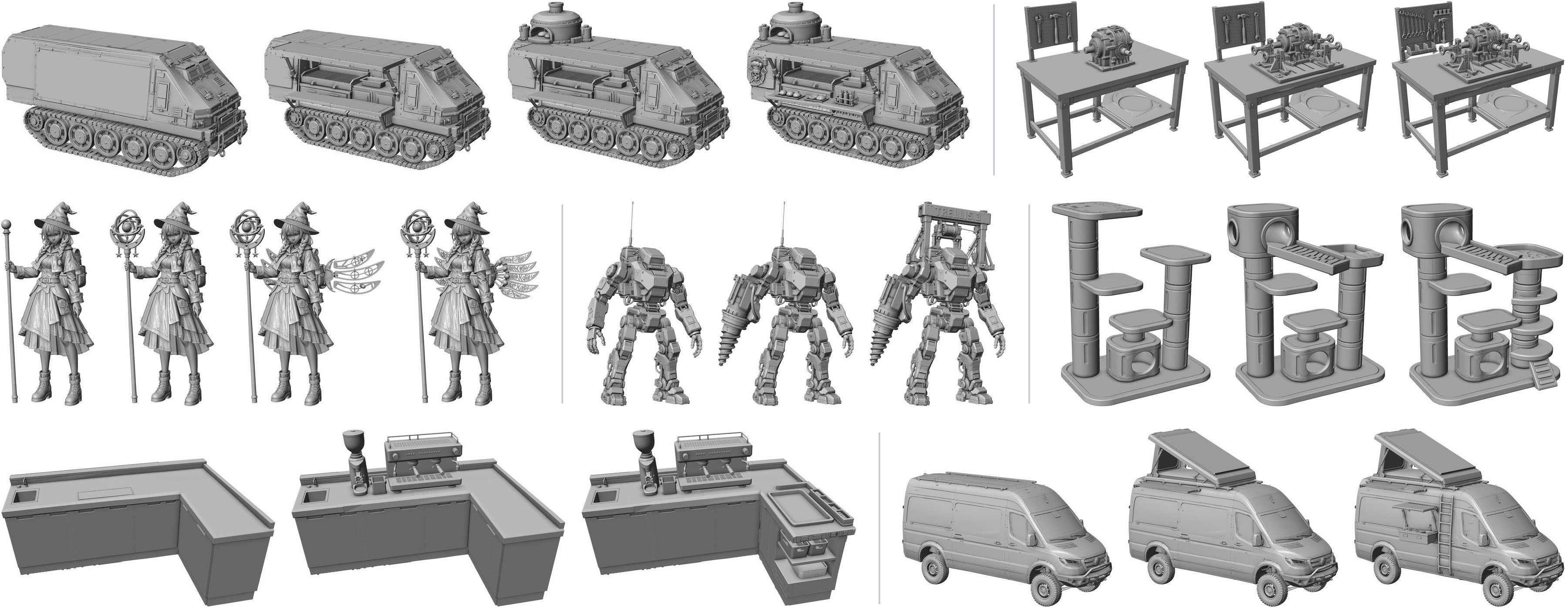}
  \caption{\textbf{Multi-turn editing at $2048^3$.} Each group shows successive edits from left to right.}
  \label{fig:multiturn_gallery}
\end{figure}

For sequential edits (\cref{fig:multiturn_loop,fig:multiturn_gallery}), the agent retains the $2048^3$ field generated in Loop~1 and renders its current mesh in clay shading at each turn.
It selects a 3D edit box and edits the current rendering rather than the original reference, so the semantic guide reflects changes accepted in earlier turns. Surrounding blocks provide clean context.
After each update, only the field inside that turn's box can differ. A block outside every edit box therefore remains bitwise identical to its initial value.

The choice of box can itself change in response to a previous error.
In \cref{fig:multiturn_loop}, the first edit (Loop~2) leaves an unintended gap in the serving counter.
The second edit adds rooftop equipment without touching the counter. For the third edit (Loop~4), the agent selects a box that covers the entire damaged slab but excludes the wheels and rooftop equipment, restoring a solid counter while adding the requested details.

\clearpage
\subsection{Generative 3D Reconstruction}
\label{sec:wf_recon}

\begin{figure}[!htbp]
  \centering
  \includegraphics[width=\textwidth]{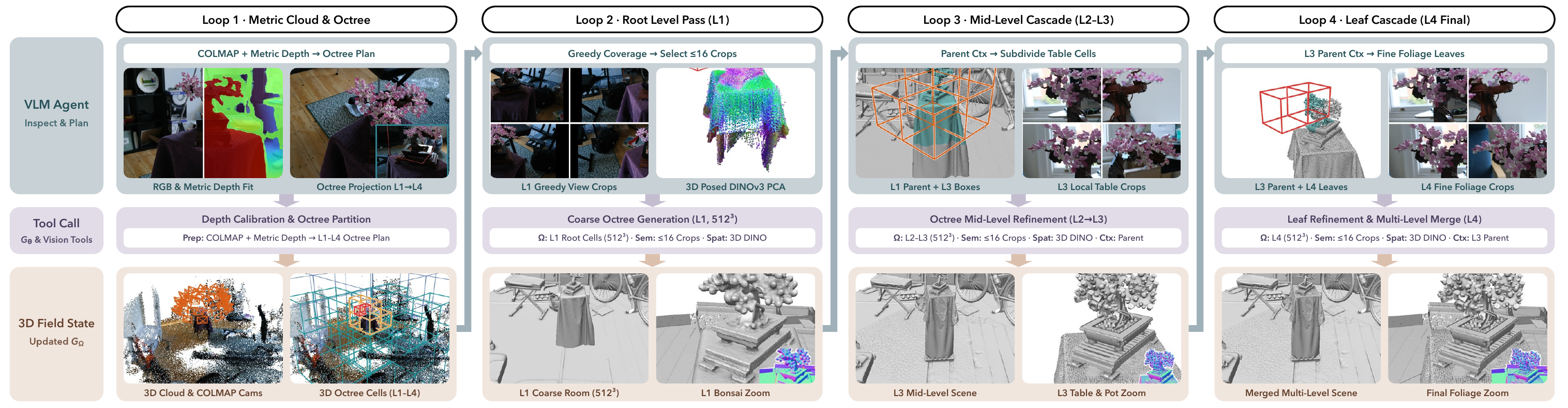}
  \caption{\textbf{Adaptive octree reconstruction of \emph{Bonsai}~\cite{barron2022mipnerf360}.} The octree concentrates finer cells around well-observed objects. Local views guide reconstruction of the tabletop and tree, while the parent field provides context from the surrounding room.}
  \label{fig:recon_loop}
\end{figure}

For generative reconstruction~\cite{schmid2026genrecon,noguchi2026t3lescope}, the available photographs determine where finer resolution is useful.
On four Mip-NeRF~360 scenes~\cite{barron2022mipnerf360}, the agent aligns depth maps with COLMAP cameras and sparse points in a gravity-aligned frame, then subdivides an octree according to multi-view projection density (\cref{fig:recon_loop}).
For each active cell, it greedily selects up to $16$ local image crops for $\mathcal C_{\rm sem}$ and lifts posed DINOv3 patch features onto 3D points for $\mathcal C_{\rm spat}$.

\begin{figure}[!htbp]
  \centering
  \includegraphics[width=\textwidth]{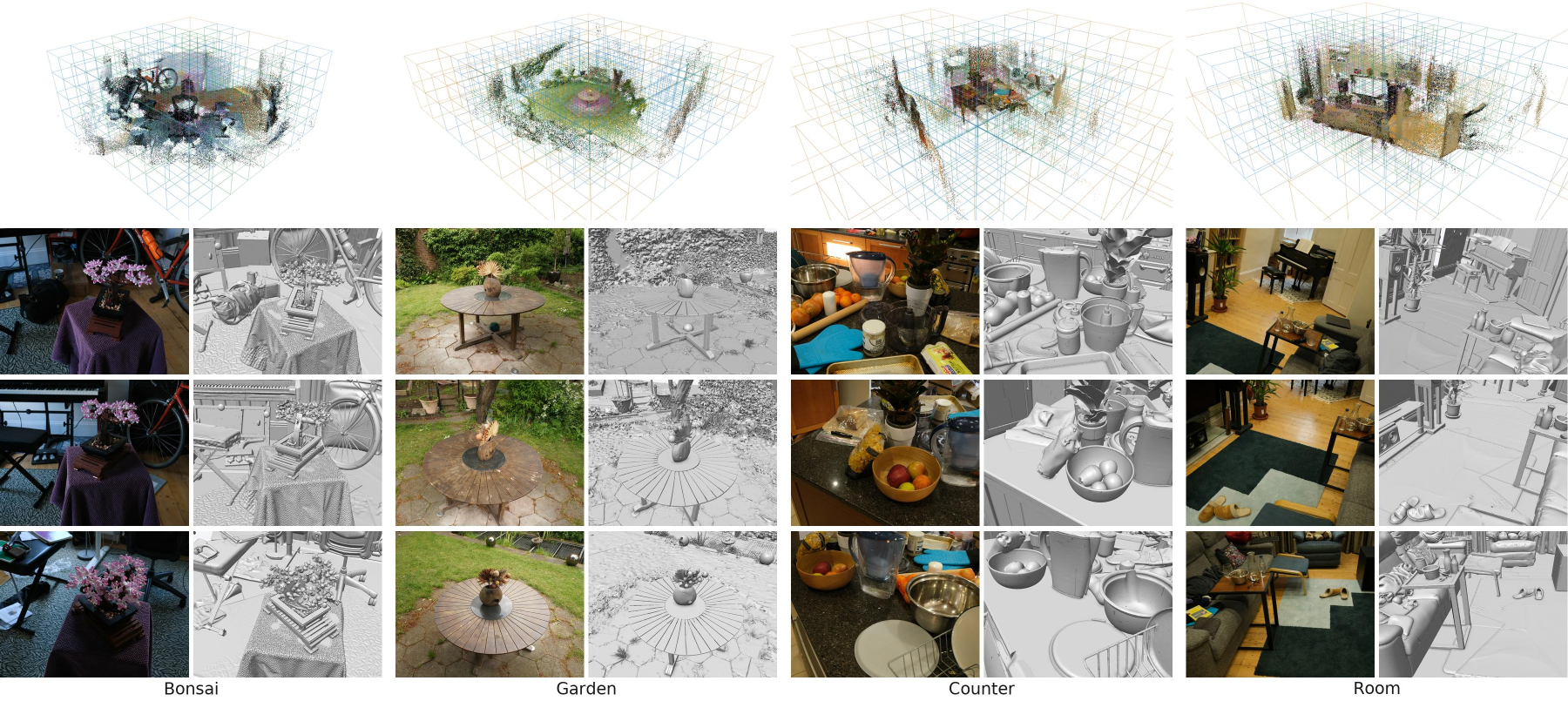}
  \caption{\textbf{Adaptive octree reconstruction across \emph{Bonsai}, \emph{Garden}, \emph{Counter}, and \emph{Room}~\cite{barron2022mipnerf360}.} Top: gravity-aligned octree hierarchies. Rows~2--4: input photographs (left) and untextured renders of the merged meshes from identical poses (right).}
  \label{fig:genrecon}
\end{figure}

Each $512^3$ child cell receives boundary context resampled from its parent (\cref{app:octree_transfer}).
Three subdivisions reduce the voxel pitch eightfold. \Cref{fig:genrecon} compares the merged meshes with the input photographs from matching viewpoints.

\clearpage
\section{Model Analysis}
\label{sec:exp_analysis}

The workflows in \cref{sec:inference,sec:workflows} use the same trained model but differ in the inputs they provide and how they guide sampling. We examine how these choices affect scene layout, surface detail, and geometry hidden from the initial view.

\paragraph{Spatial conditioning.}
An architectural photograph can reveal fine surface details yet leave the relative depths of walls ambiguous. To test whether spatial cues help preserve the layout, we use depth estimates from MoGe-2~\cite{wang2025moge2} to anchor DINOv3 patches in 3D, keeping semantic features and guidance fixed.

\begin{figure}[!htbp]
  \centering
  \includegraphics[width=0.82\textwidth]{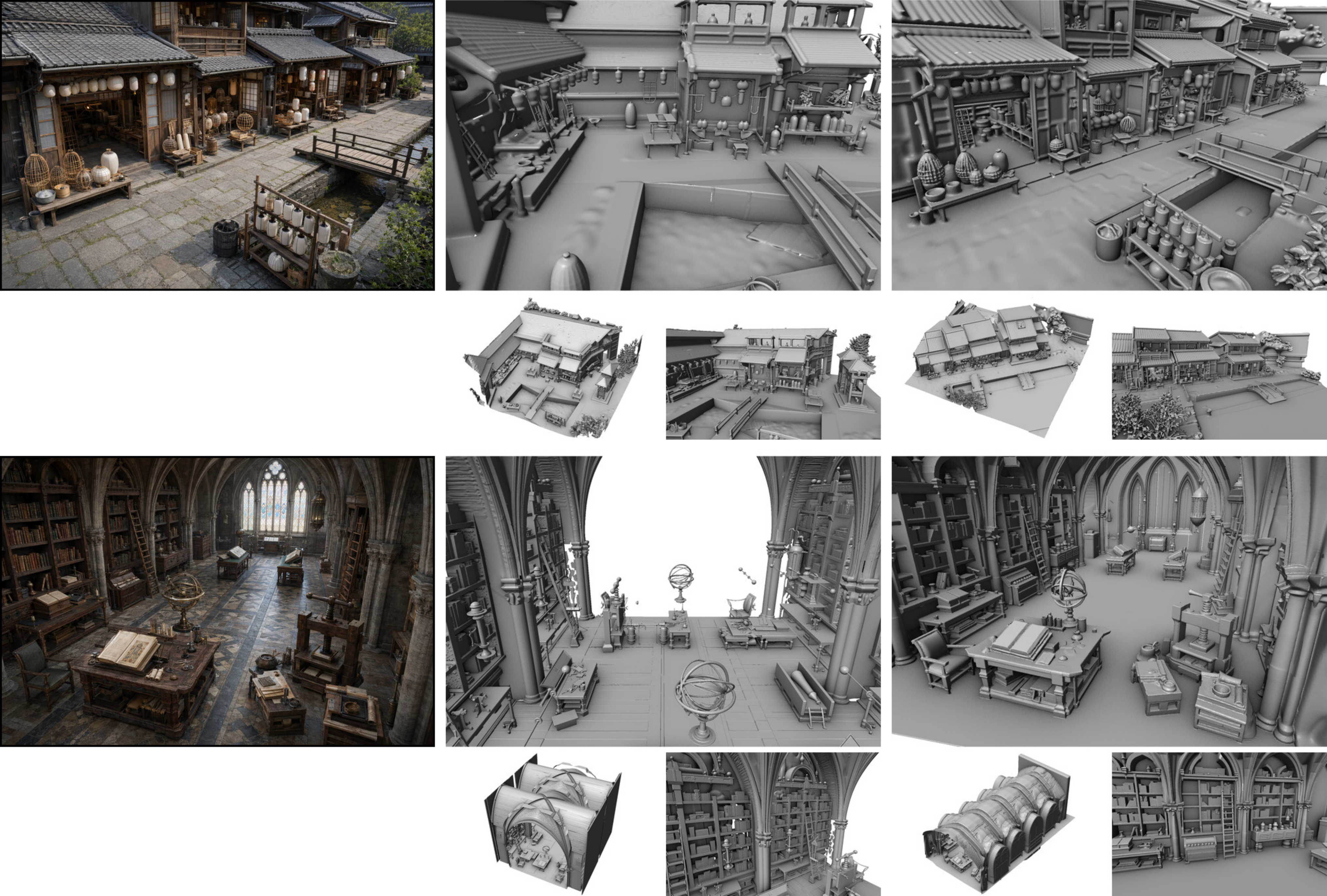}
  \caption{\textbf{Spatial conditioning.} Input image (left) and meshes generated with semantic features alone (middle) or with additional 3D-anchored patches (right). Smaller renders show additional views.}
  \label{fig:spatial_conditioning}
\end{figure}

With semantic features alone, the model reproduces the storefronts and bookshelves but changes the street layout and leaves the library open at the far end (\cref{fig:spatial_conditioning}). Spatial anchors help preserve the diagonal street and the enclosed hall with its central aisle.

\begin{figure}[!htbp]
  \centering
  \includegraphics[width=\linewidth]{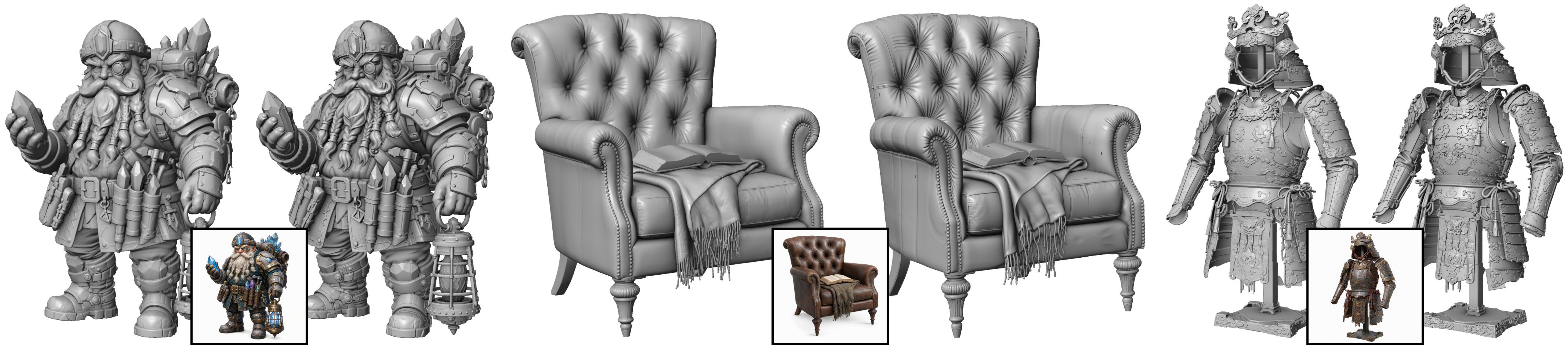}
  \caption{\textbf{Internal Guidance.} Each pair compares meshes generated without Internal Guidance ($w_{\rm ig}=1.0$, left) and with it ($w_{\rm ig}=2.5$, right). Insets show the input images.}
  \label{fig:internal_guidance}
\end{figure}

\FloatBarrier
\paragraph{Internal Guidance.}
Internal Guidance reuses the layer-$4$ prediction from the same forward pass (\cref{eq:ig_infer}). We compare $w_{\rm ig}=1.0$ and $2.5$ with the same input image and sampling schedule (\cref{fig:internal_guidance}).

Internal Guidance enhances local detail with little change to the overall shape. Folds around the chair buttons deepen, and the edges of overlapping armor plates become more distinct.

\begin{figure}[!htbp]
  \centering
  \includegraphics[width=\linewidth]{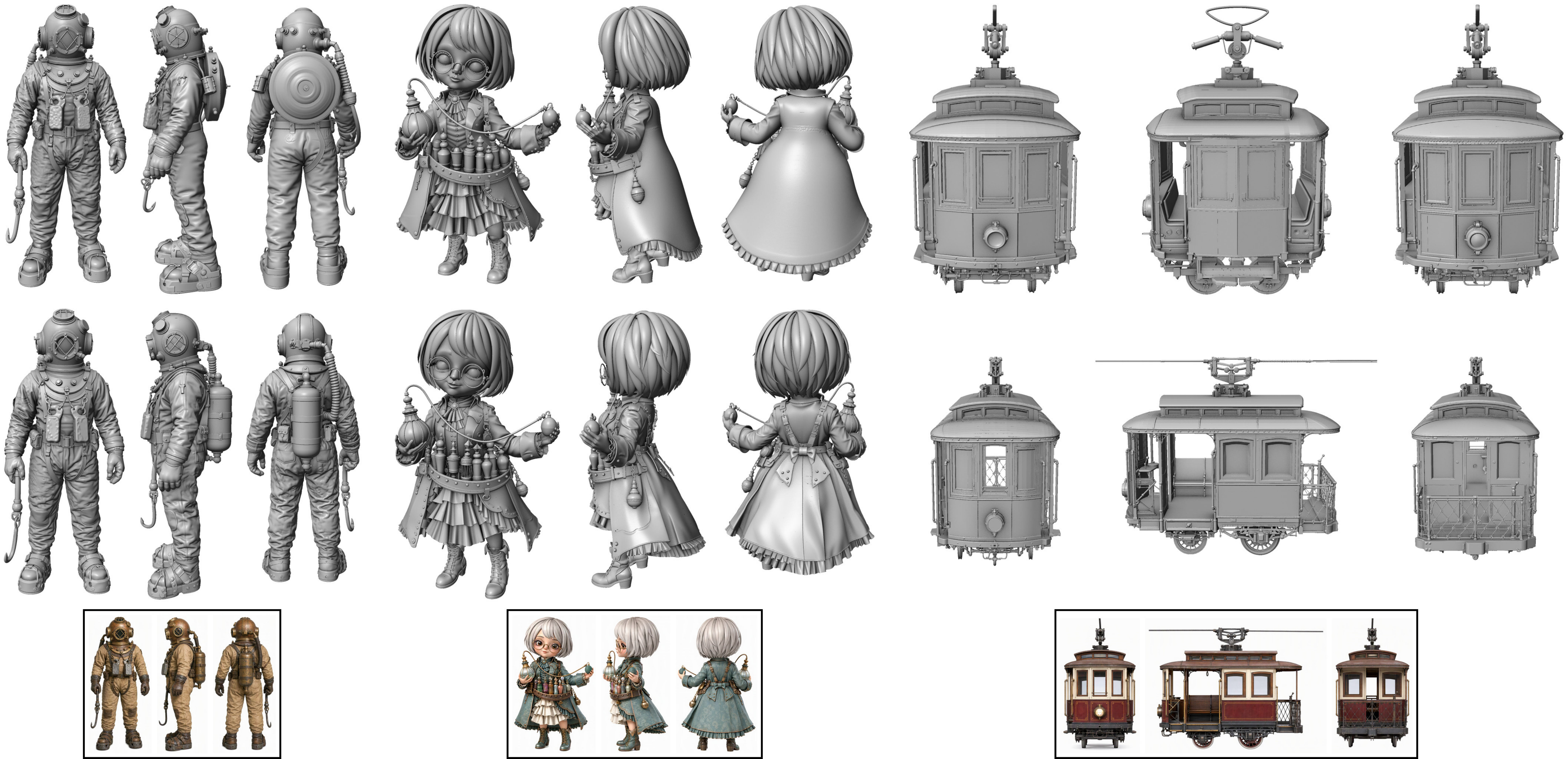}
  \caption{\textbf{Uncalibrated multi-view conditioning.} Front, side, and rear views of meshes generated from the front image alone (top) or all three images (middle). The input images appear in the bottom row.}
  \label{fig:multiview_conditioning}
\end{figure}

\FloatBarrier
\paragraph{Uncalibrated multi-view conditioning.}
A frontal image reveals little about an object's back. We test whether side and rear views resolve this ambiguity without explicit 3D registration (\cref{fig:multiview_conditioning}). In both settings, we use only the semantic branch and supply neither view labels nor camera parameters.

Given only the front image, the model places a round pack on the diver's back. With the additional views, it recovers the cylindrical tank and hose. It also reproduces the crossed straps on the doll's back and the elongated tram cabin with open platforms at both ends.

\FloatBarrier
\section{Conclusion and Future Work}
\label{sec:conclusion}

We presented a unified 3D geometry generation model for closed-loop agentic workflows.
By formulating whole-shape creation, detail refinement, shape completion, spatial outpainting, and part generation as conditional flow matching within a target domain, our framework replaces task-specific pipelines with a single callable primitive across spatial resolutions.
Our VAE-free, local--global DiT directly predicts a continuous surface-displacement field conditioned on semantic references, 3D spatial cues, and clean geometric context.
This representation supports open and non-manifold surfaces and enables coarse-to-fine generation at high resolutions.
At a fixed resolution, each edit preserves the field outside its target domain exactly, so agents can reuse the result across successive turns without re-encoding drift.

\paragraph{Limitations and future work.}
Sparse Marching Cubes can soften fine creases, and the local O-Voxel decoder in \cref{fig:vf_ovoxel_mesher} was tested on ground-truth fields.
One direction is to adapt that decoder or Faithful Contouring~\cite{luo2025faithful} to the errors in generated fields.
The current model also produces untextured geometry. Extending local updates to physically based materials and reducing sampling cost through step distillation or Pyramid Flow would make repeated edits more practical.

Evaluating complete editing trajectories is another open problem.
Alongside final shape quality and computational cost, a useful measure of an agent's performance is how reliably it detects and repairs errors without undoing successful edits.

\clearpage
\bibliographystyle{ieeenat_fullname}
\bibliography{references}
\clearpage
\appendix
\begin{center}
{\LARGE\msftsans\bfseries\color{msftdark}Supplementary Material\par}
\end{center}
\noindent\textbf{Implementation.} \Cref{app:field,app:arch,app:data,app:inference} describe field conversion, network specifications, training data and inference settings.

\noindent\textbf{Evidence.} \Cref{app:camera,app:eval} give the attention probes and evaluation protocols. \Cref{app:gallery} presents additional results for part decomposition and image-to-3D generation.
\section{Field Conversion and Mesh Extraction}\label{app:field}

\paragraph{Numerical behavior of the spherical encoding.}
At the band radius $r=\tau=8$ voxels, the cubic term in \cref{eq:sphere_map} gives $\alpha(\tau)=\pi\tanh 3\approx 0.995\pi$.
The directional channels already have norm $\sin\alpha(\tau)\approx 0.016$, and $1+\cos\alpha(\tau)<2\times10^{-4}$.
The encoding thus approaches the same free-space value in every direction without a hard cutoff.

\begin{figure}[!hb]
  \centering
  \includegraphics[width=0.49\textwidth]{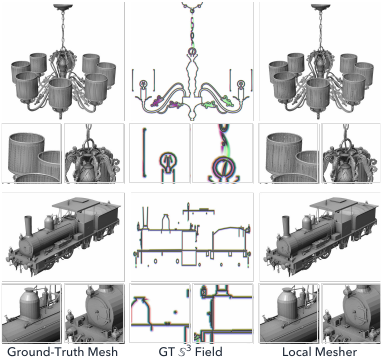}
  \caption{\textbf{Local O-Voxel decoding of ground-truth fields at $1024^3$.} From left to right: the original mesh, a cross-section of its $\mathbb{S}^3$ field with $\boldsymbol{\phi}_{1:3}$ mapped to RGB within the $\tau=8$-voxel band, and the locally decoded mesh. The smaller panels below each example show magnified details.}
  \label{fig:vf_ovoxel_mesher}
\end{figure}

\paragraph{Online field computation and mesh extraction.}
During training, we run GPU bounding-volume hierarchy (BVH) queries inside active $16^3$ macro-blocks to compute exact nearest surface points and evaluate \cref{eq:sphere_map} online.
At zero displacement, we set $\boldsymbol{\phi}=(0,0,0,1)^\top$ by continuity.
At inference, we recover the angle and direction directly from the four predicted channels, denoted by $\widehat{\boldsymbol{\phi}}_{1:3}$ and $\widehat{\phi}_4$. The common factor of $1/3$ cancels in both calculations above the numerical threshold:
\begin{equation}
  \widehat{\alpha}(\mathbf{p}) = \operatorname{atan2}\!\left(\|\widehat{\boldsymbol{\phi}}_{1:3}(\mathbf{p})\|_2,\, \widehat{\phi}_4(\mathbf{p})\right) \in [0, \pi], \qquad
  \widehat{\mathbf{u}}(\mathbf{p}) = \frac{\widehat{\boldsymbol{\phi}}_{1:3}(\mathbf{p})}{\max\!\left(\|\widehat{\boldsymbol{\phi}}_{1:3}(\mathbf{p})\|_2, \varepsilon\right)},
  \label{eq:inverse_map}
\end{equation}
with $\varepsilon = 10^{-8}$.
We clamp $\widehat{\alpha}(\mathbf{p}) / \pi$ to $[0, 1 - 10^{-6}]$ and solve $z + 2z^3 = \operatorname{artanh}(\widehat{\alpha} / \pi)$ via Newton--Raphson to obtain $\widehat{r}(\mathbf{p}) = \tau \widehat{z}(\mathbf{p})$ and $\widehat{\mathbf{d}}_{\text{euc}}(\mathbf{p}) = (\widehat{r}(\mathbf{p}) / R)\widehat{\mathbf{u}}(\mathbf{p})$.
For all mesh-based results we extract a surface at a small positive distance with sparse Marching Cubes~\cite{lorensen1987marching}, then project vertices along $\widehat{\mathbf d}_{\mathrm{euc}}$.
To verify that the $\mathbb{S}^3$ field itself retains sharp sub-voxel topology, we also train a local five-layer SiLU MLP ($1.05\text{M}$ parameters) on $5^3 \times 4$ neighborhoods of ground-truth $1024^3$ fields to predict O-Voxel~\cite{xiang2025trellis2} dual vertices and edge crossings (\cref{fig:vf_ovoxel_mesher}), recovering open single-layer rims, fine chains, and sharp creases without global sign propagation.

\FloatBarrier
\section{Architecture Specifications}\label{app:arch}

\paragraph{Local--global packing and unpacking.}
Both noisy target blocks ($t \in (0, 1]$) and clean context blocks ($t = 0$) pass through the same two-stage packing encoder (\cref{tab:arch}): $4\times 4\times 4$ space-to-depth grouping maps each $16^3 \times 4$ block into $4^3$ sub-blocks of width $384$, two timestep-modulated SwiGLU~\cite{shazeer2020glu} blocks produce a retained $4^3$ local skip feature for target blocks, and a second $4\times 4\times 4$ packing step yields one $2048$-d global token per macro-block.
After the trunk, we slice off context tokens, project each target token into $4^3 \times 3 \times 384 = 73{,}728$ shift/scale/gate parameters to modulate the retained $4^3$ local skips through two local SwiGLU decoder blocks, and unpack back to $N_{\text{tgt}} \times 16^3 \times 4$.

\begin{table}[!htbp]
  \centering
  \scriptsize
  \setlength{\tabcolsep}{3pt}
  \renewcommand{\arraystretch}{1.15}
  \begin{tabular}{@{}*{2}{>{\raggedright\arraybackslash}p{0.18\textwidth}}>{\raggedright\arraybackslash}p{0.32\textwidth}>{\raggedright\arraybackslash}p{0.14\textwidth}r@{}}
    \toprule
    \textbf{Module} & \textbf{Spatial / Token Res.} & \textbf{Layer / Block Specification} & \textbf{Output Dim.} & \textbf{Params} \\
    \midrule
    \multicolumn{5}{@{}p{\textwidth}@{}}{\emph{\textbf{Timestep \& AdaLN Modulation:} shared across trunk width $2048$ and local sub-block width $384$ ($t \in (0,1]$ on $\Omega$, $t=0$ on $\Omega_{\text{ctx}}$)}} \\
    Timestep \& AdaLN Proj. & Per-token $t \in [0, 1]$ & Sinusoidal MLP ($2048$-d / $384$-d) + $6 \times 2048$ trunk and $3 \times 384$ local AdaLN heads & $2048$ / $384$ & $31.13\text{M}$ \\
    \midrule
    \multicolumn{5}{@{}p{\textwidth}@{}}{\emph{\textbf{Local--Global Voxel-Field Packing Encoder \& Unpacking Decoder:} shared across target $\Omega$ ($t \in (0,1]$) and context $\Omega_{\text{ctx}}$ ($t=0$)}} \\
    Stage-1 Sub-block Pack & $N \times 16^3 \times 4 \to N \times 4^3 \times 384$ & $4\times 4\times 4$ space-to-depth + $256 \to 384$ linear projection & $N \times 4^3 \times 384$ & $0.10\text{M}$ \\
    Local Feature Encoder & $N \times 4^3 \times 384$ & $2 \times$ timestep-modulated $384$-d SwiGLU (hidden $1024$), retained as $4^3$ skip & $N \times 4^3 \times 384$ & $2.37\text{M}$ \\
    Stage-2 Block Pack & $N \times 4^3 \times 384 \to N \times 2048$ & $4\times 4\times 4$ space-to-depth + $24{,}576 \to 2048$ linear projection & $N \times 2048$ & $50.33\text{M}$ \\
    Stage-2 Skip Modulation & $N_{\text{tgt}} \times 2048 \to N_{\text{tgt}} \times 4^3 \times 3 \times 384$ & $2048 \to 73{,}728$ linear projection for per-sub-block shift, scale, and gate & $N_{\text{tgt}} \times 4^3 \times 1152$ & $151.07\text{M}$ \\
    Local Feature Decoder & $N_{\text{tgt}} \times 4^3 \times 384$ & $2 \times$ spatially modulated $384$-d SwiGLU (hidden $1024$) fusing trunk + $4^3$ skip & $N_{\text{tgt}} \times 4^3 \times 384$ & $2.37\text{M}$ \\
    Stage-1 Voxel Unpack & $N_{\text{tgt}} \times 4^3 \times 384 \to N_{\text{tgt}} \times 16^3 \times 4$ & $384 \to 256$ linear projection + $4\times 4\times 4$ depth-to-space unpacking & $N_{\text{tgt}} \times 16^3 \times 4$ & $0.10\text{M}$ \\
    \midrule
    \multicolumn{5}{@{}p{\textwidth}@{}}{\emph{\textbf{Single-Stream 3D DiT Trunk:} $32$ layers, width $2048$, $16$ heads $\times 128$ dim, SwiGLU hidden $6144$ ($88.24\text{M}$ params/block)}} \\
    Joint Self-Attn ($\times 32$) & $(N_{\text{tgt}} + N_{\text{ctx}}) \times 2048$ & Per-token timestep-modulated Gated Self-Attn with 3D RoPE and QK-RMSNorm & $N \times 2048$ & $538.31\text{M}$ \\
    Parallel Cross-Attn ($\times 32$) & $(N_{\text{tgt}} + N_{\text{ctx}}) \times 2048$ & Position-free semantic Gated Cross-Attn + Window-$8^3$ halo-$4$ 3D RoPE spatial Cross-Attn & $N \times 2048$ & $1{,}076.63\text{M}$ \\
    Feed-Forward ($\times 32$) & $(N_{\text{tgt}} + N_{\text{ctx}}) \times 2048$ & Per-token timestep-modulated $2048$-d SwiGLU FFN (hidden $6144$) & $N \times 2048$ & $1{,}208.88\text{M}$ \\
    Internal Guidance Head & Trunk Layer $4$ & Dedicated $2048 \to 73{,}728$ modulation + shared Local Feature Decoder for $\widehat{G}_\Omega^{\text{inter}}$ & $N_{\text{tgt}} \times 16^3 \times 4$ & $151.07\text{M}$ \\
    \midrule
    \multicolumn{5}{@{}p{\textwidth}@{}}{\emph{\textbf{Decoupled Multimodal Condition Encoders:} $5$ Transformer layers each, width $2048$, $16$ heads $\times 128$ dim, SwiGLU hidden $6144$}} \\
    Semantic Encoder ($\mathcal{C}_{\text{sem}}$) & Variable-length global seq. & $8192\to 2048$ and $4096\to 2048$ MLPs + $5$ NoPE Gated Self-Attn/SwiGLU blocks & $2048$-d tokens & $306.49\text{M}$ \\
    Spatial PointNet & Occupied $16^3$ blocks & $8$-band Fourier ($153\to 384$) + $2 \times \text{SwiGLU}$ + multi-moment pool + $2 \times 2048$-d SwiGLU & $2048$-d tokens & $80.31\text{M}$ \\
    Spatial Encoder ($\mathcal{C}_{\text{spat}}$) & 3D DINOv3 + PointNet & $4096\to 2048$ DINO MLP + $5$ Window-$8^3$ halo-$4$ 3D RoPE Gated Self-Attn/SwiGLU blocks & $2048$-d tokens & $285.51\text{M}$ \\
    \midrule
    \multicolumn{4}{@{}p{0.86\textwidth}}{\textbf{Total Trainable Parameters in $\mathcal{G}_\theta$} \emph{(excluding frozen Qwen3-VL-2B-Instruct at $2.13\text{B}$ and DINOv3-ViT-L/16 at $0.30\text{B}$)}} & $\mathbf{3{,}884.66\text{M}}$ \\
    \bottomrule
  \end{tabular}
  \caption{\textbf{Architectural specifications and parameter counts of $\mathcal{G}_\theta$.} Here $N = N_{\text{tgt}} + N_{\text{ctx}}$ denotes the total active $16^3$ macro-blocks across target $\Omega$ and clean context $\Omega_{\text{ctx}}$.}
  \label{tab:arch}
\end{table}

\FloatBarrier
\subsection{Condition Encoders}

\paragraph{Dual-backbone position-free semantic encoder.}
The Qwen3-VL input begins with a system message specifying the operation. The user message lists all $V \ge 0$ visual references as numbered placeholders \texttt{Picture 1} through \texttt{Picture $V$}, followed by the natural-language task prompt and a slot manifest. We preserve each image's aspect ratio without letterbox padding.
To combine cross-modal reasoning with dense visual detail, we extract frozen features from two complementary backbones: Qwen3-VL-2B-Instruct~\cite{bai2025qwen3vl} resizes each image to a $384^2$-pixel area budget, strips fixed system-template prefix tokens, and concatenates hidden states from four evenly spaced layers $\{7, 14, 21, 28\}$ into $8192$-dimensional multimodal tokens; DINOv3-ViT-L/16~\cite{simeoni2025dinov3} resizes each image to a $512^2$-pixel area budget, retains the class token, four register tokens, and $16 \times 16$ patch tokens, and concatenates hidden states from layers $\{6, 12, 18, 24\}$ into $4096$-dimensional visual tokens.
Two separate two-layer MLPs project both sequences to model width $2048$, after which they are concatenated and refined by a five-layer Transformer encoder with QK-RMSNorm, per-head gated self-attention~\cite{qiu2025gated}, SwiGLU feed-forward blocks, and no positional embeddings.

\paragraph{3D-anchored DINOv3 patch branch.}
Whereas $\mathcal{C}_{\text{sem}}$ encodes 2D images without camera pose or 3D coordinates, the visual branch of $\mathcal{C}_{\text{spat}}$ lifts multi-view DINOv3 patch features into the 3D generation frame whenever per-pixel 3D surface coordinates are supplied.
At voxel resolution $R$ with macro-block grid resolution $R_{\text{blk}} = R / 16$ per canonical unit length, a fixed $512 \times 512$ image grid would under-resolve $1024^3$ and $2048^3$ geometry; we therefore select the spatial DINOv3 input resolution dynamically from $S_{\text{spat}} \in \{512, 768, 1024, 1280, 1536, 1792, 2048\}$ so patch grid resolution $S_{\text{spat}} / 16$ scales with $R_{\text{blk}}$.
After extracting the four-layer $4096$-dimensional DINOv3 features at resolution $S_{\text{spat}}$, we discard the global class and register tokens and retain only spatial $16 \times 16$ patch tokens.

To assign each $16 \times 16$ image patch $p$ an accurate 3D anchor free of background depth bleeding, let $\mathbf{P}_{\text{surf}}(u, v) \in [-0.5, 0.5]^3$ and $M_{\text{fg}}(u, v) \in \{0, 1\}$ denote the canonical 3D surface coordinate map and binary foreground mask aligned with the $S_{\text{spat}}$ frame over pixel support $\mathcal{P}_p$.
We compute the patch anchor $\mathbf{X}_p \in [-0.5, 0.5]^3$ via foreground-masked area pooling:
\begin{equation}
  \mathbf{X}_p = \frac{\sum_{(u,v) \in \mathcal{P}_p} M_{\text{fg}}(u,v)\,\mathbf{P}_{\text{surf}}(u,v)}{\sum_{(u,v) \in \mathcal{P}_p} M_{\text{fg}}(u,v)},
  \label{eq:spatial_pool}
\end{equation}
and discard any patch whose foreground coverage vanishes.
Each retained anchor maps to continuous macro-block coordinates $\tilde{\mathbf{c}}_p \in [0, R_{\text{blk}}]^3$, given by $\tilde{\mathbf{c}}_p = R_{\text{blk}}(\mathbf{X}_p + 0.5)$ on $[-0.5, 0.5]^3$.
Crucially, the \emph{Add 3D Pos \& Concat} stage in \cref{fig:architecture} pairs each projected $2048$-dimensional DINOv3 patch token with $\tilde{\mathbf{c}}_p$ to drive continuous 3D Rotary Position Embeddings (3D RoPE)~\cite{su2024roformer} on attention queries and keys rather than adding a coordinate MLP into the feature channels, preserving sub-block geometric precision without perturbing visual feature magnitudes.

\paragraph{Sign-invariant voxelized PointNet branch.}
Independently of 3D-anchored visual patches, an input surface point cloud $\{(\mathbf{x}, \mathbf{n})\}$ with $\mathbf{x} \in [-0.5, 0.5]^3$ and unit normals $\mathbf{n}$ is partitioned directly into occupied $16^3$ macro-blocks without requiring images or camera poses.
Within each occupied macro-block $\mathbf{b} \in \{0, \dots, R_{\text{blk}} - 1\}^3$, every point is represented by its normalized intra-block offset in $[-0.5, 0.5]^3$ relative to the block center together with six quadratic normal products:
\begin{equation}
  \mathbf{q}(\mathbf{n}) = \big[n_x^2,\, n_y^2,\, n_z^2,\, \sqrt{2}n_x n_y,\, \sqrt{2}n_x n_z,\, \sqrt{2}n_y n_z\big]^\top,
  \label{eq:sign_inv_normal}
\end{equation}
satisfying $\mathbf{q}(-\mathbf{n}) = \mathbf{q}(\mathbf{n})$ so inconsistently oriented normals yield identical descriptors.
This nine-dimensional vector is lifted via eight-band sinusoidal Fourier features to $153$ channels, processed by two $384$-dimensional residual SwiGLU blocks, normalized with RMSNorm, and pooled per macro-block via concatenated mean, mean-square, and max statistics into $1152$ channels, before two $2048$-dimensional residual SwiGLU blocks emit one point token per occupied block anchored at its continuous block center $\mathbf{b} + 0.5 \in [0, R_{\text{blk}}]^3$ in the same macro-block frame as $\tilde{\mathbf{c}}_p$.

\paragraph{Spatial condition encoder and windowed-$8^3$ halo cross-attention.}
Active spatial tokens from either or both branches are concatenated in shared $2048$-dimensional feature and macro-block coordinate space and refined by a five-layer Spatial Condition Encoder prior to conditioning all $32$ DiT trunk blocks; when $\mathcal{C}_{\text{spat}} = \varnothing$, both spatial encoding and spatial cross-attention are bypassed cleanly.
Both the spatial encoder and the trunk's spatial cross-attention partition queries into non-overlapping $8 \times 8 \times 8$ macro-block windows, each attending to spatial keys and values within a concentric four-macro-block halo ($16^3$ receptive span) under continuous 3D RoPE, eliminating window seams without alternating window shifts while outputting zero on empty neighborhoods prior to gating.

\paragraph{Single-stream trunk.}
The 32-layer DiT trunk concatenates $N_{\text{tgt}}$ noisy target tokens and $N_{\text{ctx}}$ clean ($t = 0$) context tokens with per-token AdaLN modulation.
Each layer runs joint 3D RoPE gated self-attention (QK-RMSNorm), parallel semantic and windowed-$8^3$ spatial gated cross-attention:
\begin{equation}
  \mathbf{h} \leftarrow \mathbf{h} + \operatorname{CrossAttn}_{\text{sem}}(\mathbf{h}, \mathcal{C}_{\text{sem}}) + \operatorname{CrossAttn}_{\text{spat}}(\mathbf{h}, \mathcal{C}_{\text{spat}}),
  \label{eq:parallel_xattn}
\end{equation}
and a SwiGLU FFN.

\FloatBarrier
\section{Data and Training Details}\label{app:data}

\subsection{Data Curation}
\label{sec:datasets}

\paragraph{Object filtering and normal-map unbaking.}
We retain objects with an aesthetic score of at least $4.5$, valid multi-view renders, and at most $10^6$ faces.
For the unbaking procedure in \cref{sec:data_construction}, we check triangle validity, displacement bounds, and agreement with the target normals.
In addition to the $53{,}940$ normal-map unbaked meshes (\cref{fig:cond_randomization}e, left), we obtain $89{,}421$ smooth-unbaked meshes.
During continued training, \emph{Whole-Shape Generation} samples $80\%$ original meshes, $10\%$ normal-map unbaked high-poly meshes, and $10\%$ smooth-unbaked meshes, whereas \emph{Detail Refinement} supervises directly on paired low-poly proxy and normal-map unbaked high-poly meshes.

\paragraph{Part-assembly supervision.}
The assembly counts are $25{,}736$ for PartVerse-XL~\cite{ding2025fullpart}, $21{,}892$ for PartNeXt~\cite{wang2025partnext}, $16{,}023$ for 3DCoMPaT++~\cite{slim20253dcompatpp}, and $8{,}373$ for PartVerse~\cite{dong2025copart}.
We render host views and sample point clouds from the merged assembly, evaluating each component's target field without per-part re-normalization.

\paragraph{Localized region proposals.}
We precompute regions in continuous 3D coordinates. For free-form proposals, we sweep a fixed-radius sphere along a polyline connecting $4$ to $7$ control points.
We measure the surface-normal variation used in proposal ranking via multi-scale Laplacian energy.

\subsection{Online Target-Domain Construction}
\label{sec:multitask_data}

\paragraph{Target domain and context sampling.}
Each worker draws a per-sample macro-block token budget from $\{512, 1024, 2048, 4096, 8192, 16384\}$ with relative weights $(8, 4, 2, 2, 1, 1)$ and packs variable-length samples up to $16{,}384$ active macro-block tokens per consumer GPU.
At the $512$-token budget, training selects either a near-surface shell or a dense coarse volume bounded by $512$ macro-blocks (the $8^3$ cube, or non-cubic cuboids stretched up to a $2{:}1$ aspect ratio within $512$ blocks for half of dense draws), whereas localized completion grids allow up to $128$ macro-blocks along the longest axis.
Across budgets from $512$ to $16{,}384$ tokens, narrow-band training extracts one- or two-macro-block surface shells, using single-block shells exclusively at $8192$ and $16{,}384$ tokens, and determines each asset's voxel resolution between $128^3$ and $2048^3$ via binary search so its active block count matches the sampled budget.
Within the task mixture in \cref{fig:data_corpus}, refinement samples split evenly between global shells and local regions with a context halo (\cref{fig:cond_randomization}e). We include identity pairs in which the proxy and target coincide.
Completion samples uniformly from precomputed cube and capsule-chain regions, whereas outpainting uses only cubes.
Part generation samples the local part box and the full volume with equal probability.

\subsection{Multimodal Conditioning and Augmentation}
\label{sec:augmentation}

\begin{figure}[!htbp]
  \centering
  \includegraphics[width=\linewidth]{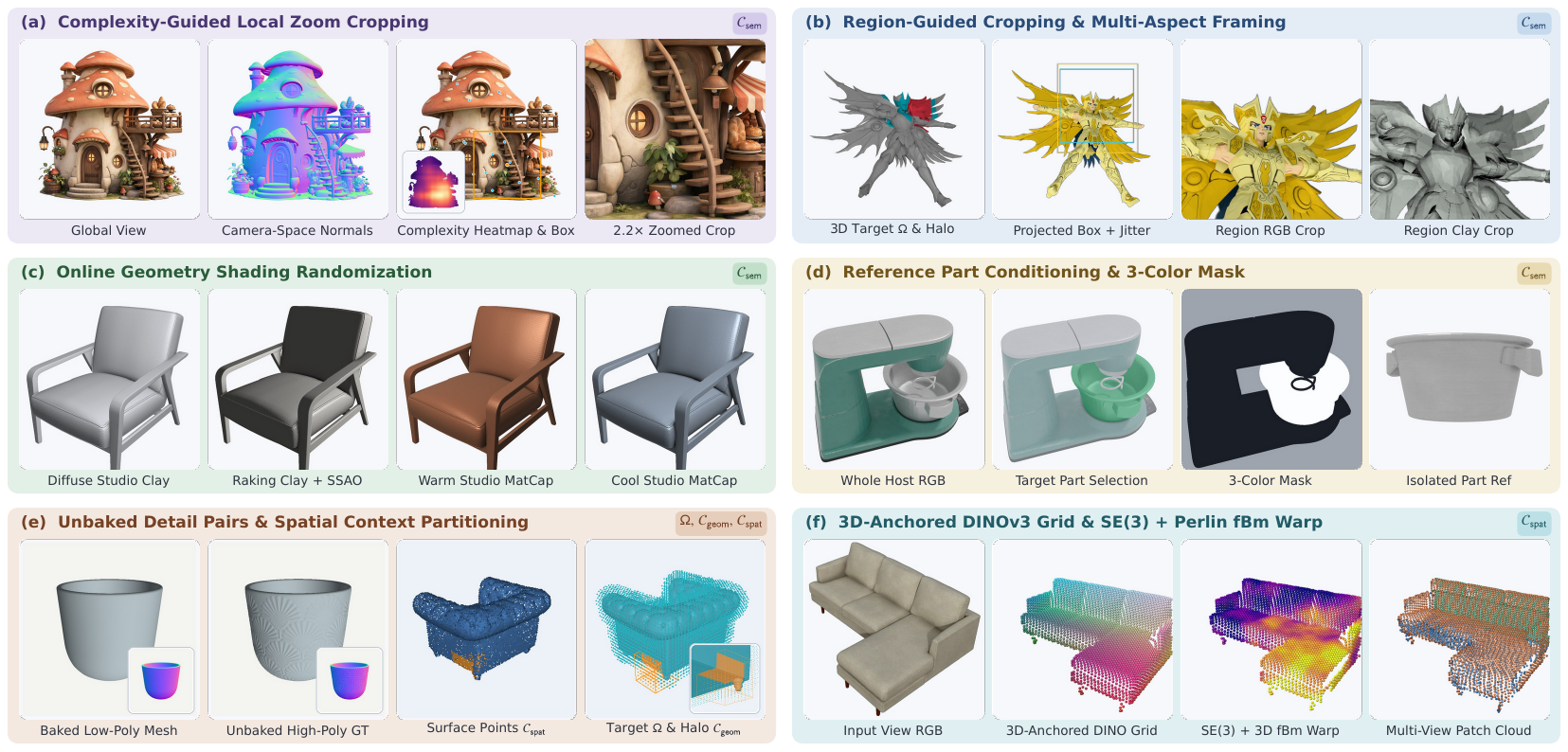}
  \caption{\textbf{Online conditioning and randomization.}
  \textbf{(a)} We sample $2\times$--$4\times$ close-ups in proportion to camera-space surface-normal variation.
  \textbf{(b)} We project the target region (red) and show its surrounding halo (cyan). Perturbing the projected crop center, scale, and aspect ratio yields paired RGB and clay views.
  \textbf{(c)} Geometry references vary from diffuse studio clay to raking light with ambient occlusion and warm or cool MatCap shading.
  \textbf{(d)} Host views, aligned selection masks (white: target part; black: remaining host; gray: background), and isolated part crops identify the selected component.
  \textbf{(e)} A low-poly mesh and its unbaked counterpart provide paired supervision (left). Surface points supply spatial cues, while amber and teal mark target and clean context blocks (right).
  \textbf{(f)} We lift DINOv3 patch features into 3D and perturb their anchors with a mixture of rigid $\mathrm{SE}(3)$ transformations and non-rigid Perlin fractional Brownian motion.}
  \label{fig:cond_randomization}
\end{figure}

\paragraph{Online visual rendering and cropping augmentation.}
To generalize $\mathcal{C}_{\text{sem}}$ across diverse user inputs, we randomize visual modalities, shaders, aspect ratios, and crops online:
\begin{itemize}
  \item \textbf{Modality mixtures and geometry shaders:} Global tasks sample from $10\%$ text-only, $30\%$ RGB-only, $10\%$ text plus RGB, $30\%$ RGB plus geometry, and $20\%$ text plus RGB plus geometry, whereas localized tasks always retain visual references. Paired geometry views split evenly between clay and studio MatCap shaders with randomized point lighting, ambient occlusion, and subtle tint jitter as shown in \cref{fig:cond_randomization}c.
  \item \textbf{View count and aspect-ratio randomization:} Image-conditioned samples draw $1$ to $4$ views, append camera-orientation and global-versus-local view tags with probability $0.5$, and sample image aspect ratios within $[1{:}2, 2{:}1]$ across $50\%$ square, $25\%$ sample-shared aspect, and $25\%$ per-view aspect modes while expanding crop windows on source renders without letterbox distortion.
  \item \textbf{Complexity- and region-guided cropping:} Multi-view inputs split evenly between full-object global views and zoomed local crops while retaining at least one global view in whole-shape tasks. Whole-shape local crops in \cref{fig:cond_randomization}a sample centers proportionally to local surface-normal variation at $2\times$ to $4\times$ zoom so visual tokens concentrate on intricate structures. Localized completion and outpainting crops in \cref{fig:cond_randomization}b project the 3D bounding box of $\Omega$ into each camera and apply random scale and center jitter to extract paired regional RGB and geometry views.
  \item \textbf{Part-selector subset randomization:} In \emph{Reference Part Generation}, shown in \cref{fig:cond_randomization}d, training randomly subsets whole-host views, registered three-color selection masks, unregistered isolated part crops, and part descriptions while preserving whole-object framing across host views and masks so the model handles any available combination of part cues.
\end{itemize}

\paragraph{Spatial prior simulation, resolution jitter, and non-rigid warping.}
To make $\mathcal{C}_{\text{spat}}$ resilient to incomplete, noisy, and misaligned test-time 3D priors while preserving mutual independence between its two spatial branches, we structure online spatial conditioning across three stages:
\begin{itemize}
  \item \textbf{Task-level spatial branch activation:} Standard \emph{Whole-Shape Generation}, \emph{Shape Completion}, and \emph{Spatial Outpainting} draws use 3D-anchored DINOv3 patches alone and omit spatial conditioning altogether on text-only draws. Meanwhile, point-conditioned whole-shape and completion draws, \emph{Detail Refinement}, and \emph{Reference Part Generation} supply surface, proxy, or host point clouds, operating standalone without spatial visual patches when semantic visual inputs are dropped or text-only, and jointly with 3D-anchored DINOv3 patches when spatial views are sampled.
  \item \textbf{Full and partial point-cloud simulation:} Point-conditioned samples randomize oriented point density proportionally to the active surface support and synthesize complete, outer-hull, and partial point clouds. Specifically, surface sampling spans complete 3D mesh-surface clouds covering enclosed internal structures, multi-view depth-unprojected outer-hull clouds that capture only the externally visible shell while omitting interior cavities, and single-view depth-unprojected partial clouds that retain only camera-visible front surfaces while omitting self-occluded rear geometry to mimic monocular reconstructions. In addition, whereas global tasks retain whole-object coverage, localized completion, editing, detail refinement, and local-box part draws clip point clouds strictly to $\Omega \cup \Omega_{\text{ctx}}$, exposing the PointNet branch to open-boundary partial geometry. Each cloud then undergoes random Gaussian coordinate jitter up to one fine voxel and surface-normal perturbation.
  \item \textbf{Spatial DINOv3 resolution jitter, warping, and azimuth decoupling:} Independently of point-cloud sampling, spatial DINOv3 views draw $S_{\text{spat}}$ from the discrete step-$256$ pool $\{512, 768, \dots, 2048\}$ so the patch-to-macro-block ratio $(S_{\text{spat}} / 16) / R_{\text{blk}}$ spans $[0.5, 2.0]$ (clamping to the pool endpoints $512$ and $2048$ at extreme $R_{\text{blk}}$), and perturb all 3D patch anchors in \cref{fig:cond_randomization}f directly within $[-0.5, 0.5]^3$. For each view independently, we construct a balanced rigid $\mathrm{SE}(3)$ displacement field and a four-octave 3D Perlin fractional Brownian motion field with spatial periods $0.5, 0.25, 0.125,$ and $0.0625$, normalize both fields to equal peak norm, take a random convex combination, and rescale the resulting warp to a peak displacement drawn uniformly from $[0, 0.0625]$. In global tasks, we additionally apply a random vertical-axis 3D azimuth rotation with probability $0.5$ jointly to the target field and active spatial coordinates while keeping 2D semantic views in their source camera frames, training $\mathcal{G}_\theta$ to treat $\mathcal{C}_{\text{spat}}$ as a deformable geometric scaffold while relying on $\mathcal{C}_{\text{sem}}$ for crisp surface detail.
\end{itemize}

\subsection{Conditioning Dropout}
\label{sec:curriculum}

During continued training, we apply a four-way dropout mask to the conditioning combinations in \cref{fig:data_corpus}.
We retain both semantic and spatial streams with probability $0.3$, retain only the semantic or only the spatial stream with probability $0.3$ each, and drop both with probability $0.1$.
For reference-guided part generation, every conditional state retains the host point cloud and active part selector.

\subsection{Implementation Details}
\label{sec:implementation}

Each of the two eight-GPU nodes assigns two GPUs to data production and six to optimization.
The producers extract features with frozen Qwen3-VL-2B and DINOv3-L backbones and stream prepared batches to the training GPUs.
Across both nodes, the token budget in \cref{sec:training} allows up to $196{,}608$ macro-block tokens per micro-step and $983{,}040$ per optimization step.
We use AdamW~\cite{loshchilov2019adamw} with weight decay $0.01$ and $\beta=(0.9,0.95)$.
Flow-matching timesteps $t \in [0, 1]$ are drawn from a shifted logit-normal distribution with shift factor $5.0$.

\FloatBarrier
\section{Inference Details}\label{app:inference}
\subsection{Conditioning Interface}

\begin{figure}[!ht]
  \centering
  \includegraphics[width=\textwidth]{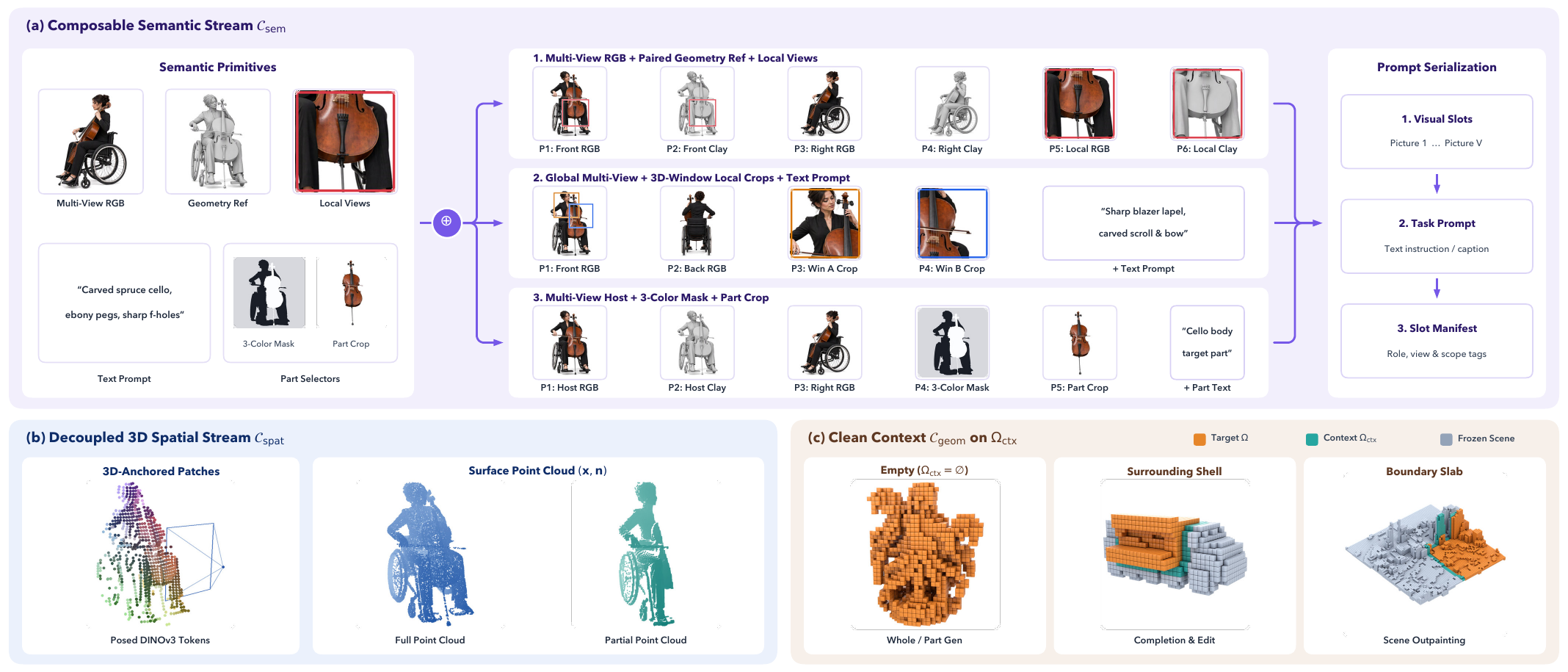}
  \caption{\textbf{Conditioning at inference.} \textbf{(a)} Visual references occupy numbered slots in the prompt. \textbf{(b)} Image patches and surface points provide spatial anchors. \textbf{(c)} Target blocks (amber) attend to clean context (teal). Frozen exterior blocks (gray) remain outside the active set.}
  \label{fig:cond_interface}
\end{figure}

The domain $\Omega$ specifies which field values the model may write.
The three conditioning streams in \cref{fig:cond_interface} specify what it can read.

\paragraph{Specifying visual references.}
The task prompt follows the numbered images. A final list identifies each image's modality, optional viewpoint, and scope (\texttt{global} or \texttt{local}).
For part generation, we list host views first, followed by registered selection masks and then isolated part crops.

\paragraph{Using existing geometry.}
When geometry guides placement but need not be preserved, we supply it through $\mathcal C_{\rm spat}$. Posed images, monocular depth estimates, and host meshes can provide 3D anchors. The model accepts anchored image patches, a point cloud, or both. A point cloud alone can guide generation with $\mathcal C_{\rm sem}=\varnothing$.
For a standalone part, the host point cloud sets the spatial frame without fixing the contact surface.

When the new surface must join the host, we supply adjacent field blocks at $t=0$ through $\mathcal C_{\rm geom}$. These blocks form a halo around an edit region or slabs along the shared faces of an extension tile. Spatial cues can still guide the new geometry inside the target.

\subsection{Sampling and Internal Guidance}
\label{sec:sampling}

At inference, each stage initializes $\Omega$ from fresh Gaussian noise and integrates $12$--$25$ Euler steps from $t = 1$ to $t = 0$ under the shifted schedule $t(s) = 5s / (1 + 4s)$ (uniform $s: 1 \to 0$).
At each step, we combine Classifier-Free Guidance with layer-$4$ Internal Guidance:
\begin{equation}
  \widehat{G}_{\Omega}^{\text{guided}} = \widehat{G}_{\Omega}
  + (w_{\text{cfg}} - 1)\!\left(\widehat{G}_{\Omega} - \widehat{G}_{\Omega}^{\text{uncond}}\right)
  + (w_{\text{ig}} - 1)\!\left(\widehat{G}_{\Omega} - \widehat{G}_{\Omega}^{\text{inter}}\right),
  \label{eq:ig_infer}
\end{equation}
where the unconditional prediction drops semantic and spatial inputs but retains the same clean geometric context.
The intermediate prediction comes from the layer-$4$ head trained in \cref{eq:flow_loss}.
We substitute $\widehat{G}_{\Omega}^{\text{guided}}$ into \cref{eq:velocity} before each Euler update.

By default, $w_{\text{cfg}}=3.0$ for $t\in[0.6,1]$ and $w_{\text{ig}}=2.5$ for $t\in[0.3,1]$.
These cover about $77\%$ and $92\%$ of the uniform $s$ schedule. Each weight is $1$ otherwise.

\subsection{Surface Support and Window Updates}
\label{sec:support_updates}

\paragraph{Selecting active blocks.}
Only the surface support passes between resolutions, not the noisy field.
We decode displacements using \cref{eq:inverse_map} and retain voxels with $\widehat{r}(\mathbf{p})<1$.
Their endpoints $\mathbf{p}+\widehat{\mathbf{d}}_{\text{euc}}(\mathbf{p})$ select macro-blocks on the next grid. A band of $b=1$ activates only blocks containing endpoints; $b=2$ adds a half-block dilation.
Whole-shape generation (\cref{fig:omega_cascade}) starts from a dense grid of $8^3$ blocks at $128^3$, uses $b = 2$ at $256^3$, and tightens to $b = 1$ from $512^3$ upward.

\paragraph{Window updates.}
For $R \le 512$, we run global 3D RoPE self-attention over $\Omega \cup \Omega_{\text{ctx}}$.
At finer scales, single assets use $32^3$-block windows. Multi-tile scenes use $16^3$, $32^3$, and $64^3$ blocks per window at $1024^3$, $2048^3$, and $4096^3$, respectively.
At each Euler step, windows read the same field state with a half-window halo on all six faces and write to disjoint target blocks.

\paragraph{Local edits.}
The structural edit in \cref{fig:local_cascade} starts from a dense box at $256^3$. At finer scales, only endpoints from the newly predicted surface contribute to the $b=1$ shell, which we clip to the box.
An edit confined to surface detail can instead use a single high-resolution $b=1$ pass.
At the original resolution, writing back the edited field leaves exterior blocks bitwise identical. Mesh triangles outside the one-voxel Marching Cubes boundary stencil also remain unchanged.

\begin{figure}[!ht]
  \centering
  \includegraphics[width=\linewidth]{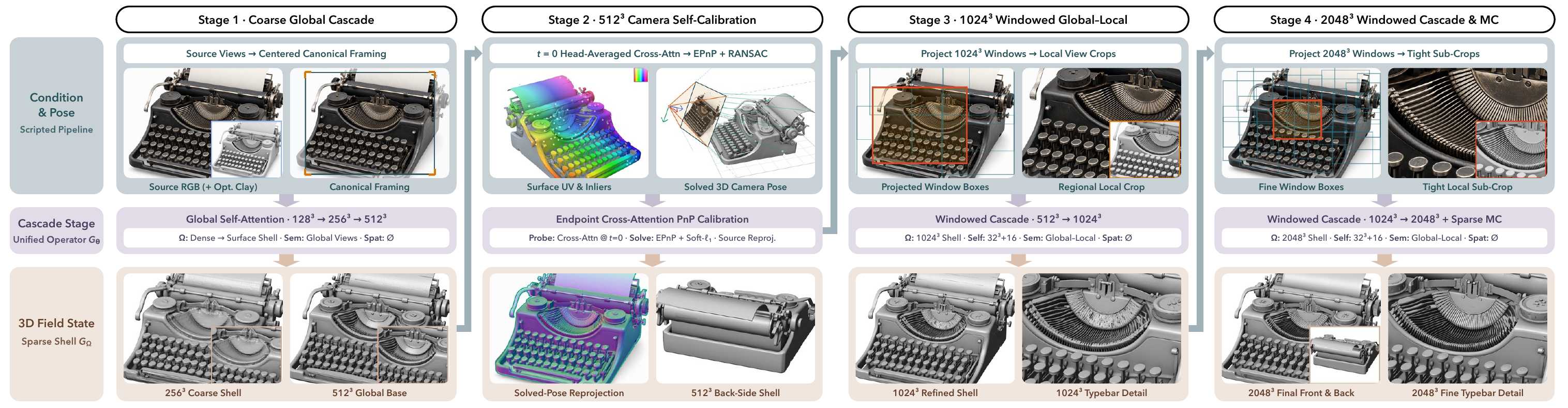}
  \caption{\textbf{Four-stage image-to-3D workflow.} The global draft supplies 3D--2D correspondences for camera calibration. Projecting refinement windows into the source image yields progressively tighter crops of the typewriter keys at $1024^3$ and $2048^3$. The clay view shown in Stage~1 is optional; the benchmark uses RGB alone.}
  \label{fig:image_workflow}
\end{figure}

\subsection{Cross-Scale Context Transfer}
\label{app:octree_transfer}
In the octree reconstruction of \cref{sec:wf_recon}, a child cell covers half the physical width of its parent at the same grid resolution.
Since the spherical encoding depends on voxel pitch, we decode the parent field into displacement vectors, interpolate them trilinearly onto the child grid, and re-encode them at the child's voxel pitch to supply clean halo context.
The finest $L_4$ cells thus match the voxel pitch of a $4096^3$ grid over the root extent or a $2048^3$ grid over an $L_2$ cell.
We clip parent surfaces against the finer child meshes before merging the levels.

\FloatBarrier
\section{Emergent Correspondence and Camera Recovery}\label{app:camera}

\subsection{Emergent 3D--2D Correspondence}
\label{sec:interpretability}

\begin{figure}[!htbp]
  \centering
  \includegraphics[width=0.80\textwidth]{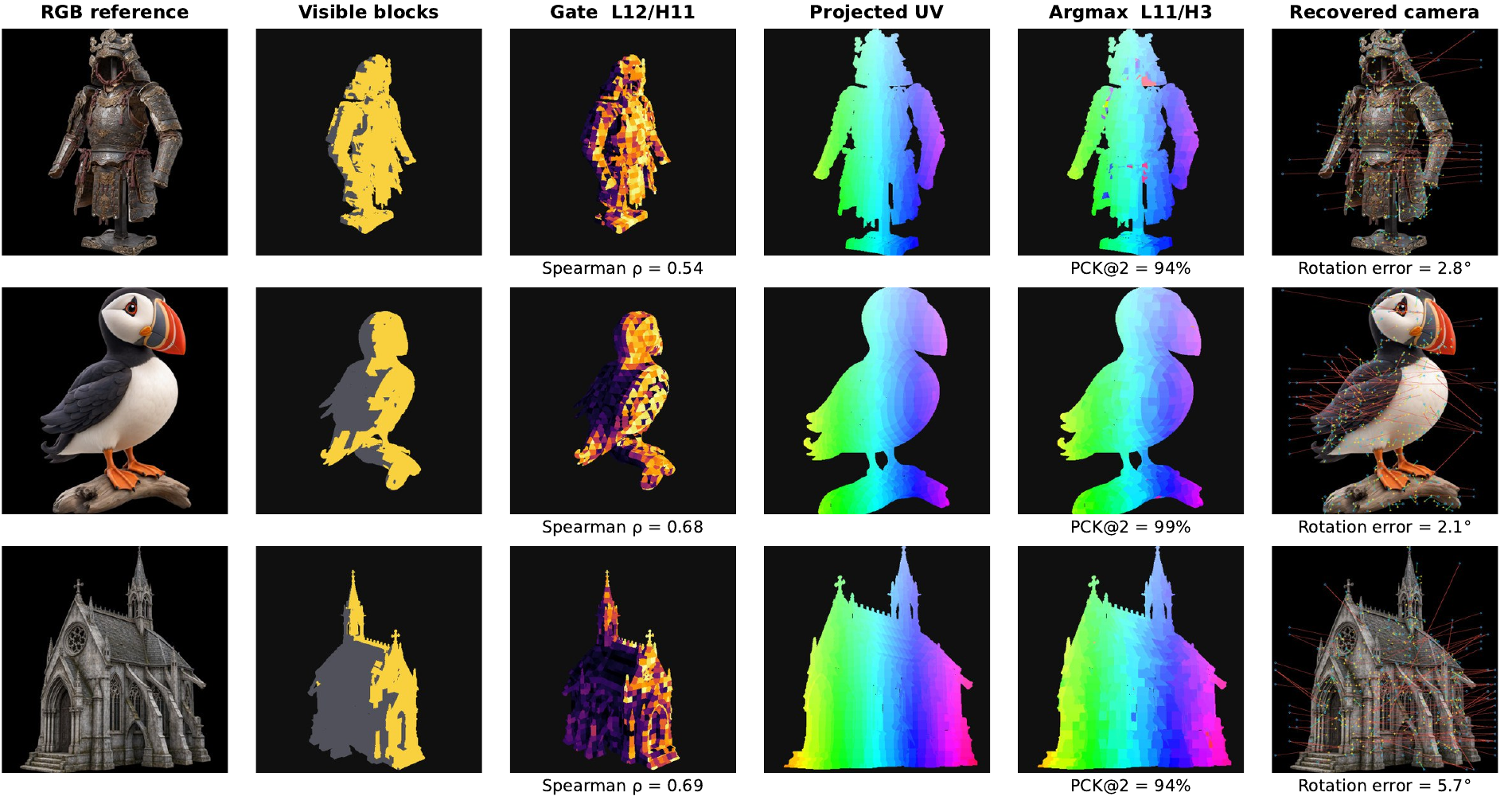}
  \caption{\textbf{Visibility and correspondence in semantic cross-attention.} From left to right: RGB input, visible $16^3$ blocks (gold, side view), L12/H11 gate (brighter is higher), ground-truth UVs, peak-attention UVs from L11/H3, and camera recovery with L11/H3 alone (patch centers in blue, reprojected block centers in yellow, canonical box in red).}
  \label{fig:attn_interpretability}
\end{figure}

The image-to-3D pipeline in \cref{sec:pipeline} requires a mapping from each 3D refinement window to the source photograph.
Although the semantic branch receives neither camera poses nor explicit correspondence supervision, its cross-attention maps reveal where visible surface blocks project into the image.
We ask two questions: does a visible 3D block attend to its projected image location, and does the attention output gate distinguish visible blocks from occluded ones (\cref{fig:attn_interpretability})?

\FloatBarrier
\paragraph{Probing protocol and evaluation metrics.}
We use one image and no spatial conditioning ($\mathcal C_{\rm spat}=\varnothing$). The $K$ semantic tokens include Qwen3-VL outputs and DINOv3 class, register, and $M=32\times32=1024$ patch tokens.

In each layer $l\in\{1,\dots,32\}$ and head $h\in\{1,\dots,16\}$, the query for block $i$ at $\mathbf X_i\in[-0.5,0.5]^3$ attends to all $K$ tokens. A channel-wise sigmoid gate $\mathbf g_i^{(l,h)}\in(0,1)^{d_h}$ modulates the output~\cite{qiu2025gated}:
\begin{equation}
  \begin{aligned}
    \mathbf{o}_i^{(l,h)} &= \mathbf{g}_i^{(l,h)} \odot \sum_{k=1}^{K} A_{i,k}^{(l,h)} \mathbf{v}_k, \\
    A_{i,k}^{(l,h)} &= \frac{\exp\!\big(\hat{\mathbf{q}}_i^\top \hat{\mathbf{k}}_k / \sqrt{d_h}\big)}{\sum_{k'=1}^{K} \exp\!\big(\hat{\mathbf{q}}_i^\top \hat{\mathbf{k}}_{k'} / \sqrt{d_h}\big)},
  \end{aligned}
  \label{eq:attn_gate}
\end{equation}
where $\hat{\mathbf{q}}_i, \hat{\mathbf{k}}_k \in \mathbb{R}^{d_h}$ denote the QK-RMSNorm query and key vectors of dimension $d_h = 128$, and $\{A_{i,p}^{(l,h)}\}_{p=1}^{M}$ slices the $M = 1024$ DINOv3 spatial patch slots without re-normalizing (so $\sum_{p=1}^{M} A_{i,p}^{(l,h)} \le 1$ measures total image-patch attention mass).
To quantify the geometric structure captured by each head without camera supervision, we probe target macro-block queries at the final denoising step $t \to 0$ at $512^3$ resolution conditioned solely on a single RGB image, using the rendering camera strictly for ground-truth evaluation.
Across a held-out cohort of $28$ benchmark objects ($2$ instances per category across all $14$ evaluation domains, disjoint from the $3$ examples in \cref{fig:attn_interpretability}), we compute two metrics per head as well as for each layer's head-averaged patch distribution $\bar{A}_{i,p}^{(l)} = \frac{1}{16}\sum_{h=1}^{16} A_{i,p}^{(l,h)}$ and mean gate (\emph{Agg.}):
\begin{itemize}
  \item \textbf{Argmax Patch Matching Accuracy ($\text{PCK@2}$, \%):} For each visible $16^3$ surface macro-block $i$, we select its highest-weight image patch $p^\star(i) = \arg\max_p A_{i,p}^{(l,h)}$ on the $32 \times 32$ DINOv3 patch grid and compare that patch's 2D center against the ground-truth perspective projection of $\mathbf{X}_i$. $\text{PCK@2}$ measures the percentage of visible surface blocks whose argmax patch center falls within two patch widths ($1/16$ of the image span, or $64$ pixels on a $1024 \times 1024$ reference canvas) of the true projection.
  \item \textbf{Gate--Visibility Rank Correlation ($\rho$):} Using the reference camera z-buffer, each active 3D surface block is labeled as visible or self-occluded, and we compute the Spearman rank correlation $\rho$ between the channel-averaged gate activation of $\mathbf{g}_i^{(l,h)}$ and binary visibility across all surface blocks of each object.
\end{itemize}

\subsection{Attention Specialization and Visibility Awareness}
\label{sec:specialization}

\begin{figure}[!htbp]
  \centering
  \begin{minipage}[t]{0.56\linewidth}
    \vspace{0pt}
    \includegraphics[width=\linewidth]{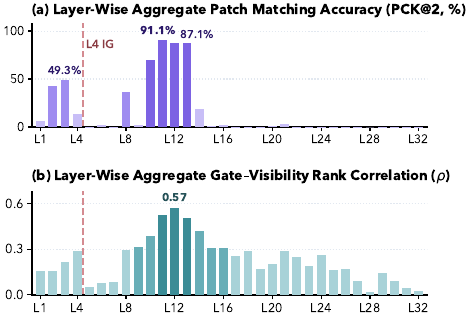}
    \caption{\textbf{Layer-wise 3D--2D correspondence ($\text{PCK@2}$) and visibility gating ($\rho$)} across all 32 trunk layers on 28 held-out objects. The dashed line marks the layer-4 IG readout.}
    \label{fig:attn_layer_summary}
  \end{minipage}\hfill
  \begin{minipage}[t]{0.42\linewidth}
    \vspace{0pt}
    \includegraphics[width=\linewidth]{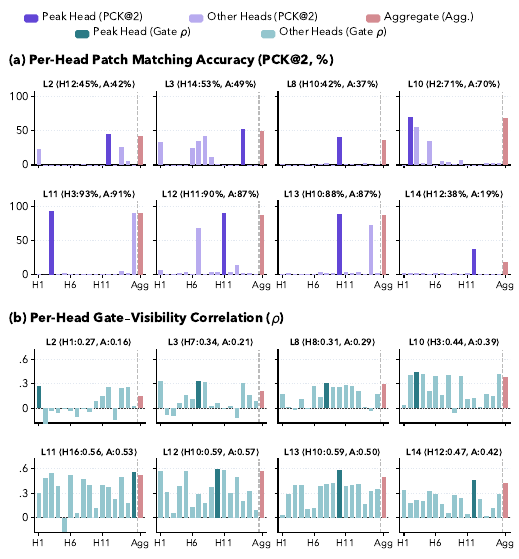}
    \caption{\textbf{Per-head breakdown} for heads H1--H16 and the layer aggregate (\emph{Agg.}) at layers 2, 3, 8, and 10--14.}
    \label{fig:attn_top_heads}
  \end{minipage}
\end{figure}

\paragraph{Correspondence.}
Matching accuracy first rises at layers $2$--$3$, before the layer-$4$ guidance head, and peaks in the middle of the network (\cref{fig:attn_layer_summary,fig:attn_top_heads}).
The layer aggregate reaches $70.4\%$ PCK@2 at layer $10$, exceeds $87\%$ at layers $11$--$13$, and drops to $19.0\%$ at layer $14$.
At layer $11$, averaging over heads gives $91.1\%$ PCK@2, while L11/H3 alone reaches $93.0\%$.
Within each of layers $10$--$13$, accurate matches concentrate in a few heads (\cref{fig:attn_top_heads}a).

\paragraph{Visibility.}
Gate activations tend to be higher on camera-facing surfaces than on self-occluded backs.
The strongest layer-level correlation with visibility is $\rho=0.57$ at layer $12$.
The best individual heads reach $\rho=0.59$ (L12/H10 and L13/H10), with per-object values up to $0.69$ for L12/H11 in \cref{fig:attn_interpretability}.
Thus the strongest visibility signal and the most precise patch matches occur in different heads.

\clearpage
\subsection{Camera Estimation}
\label{sec:camera}

At $512^3$, we run one additional pass at $t=0$ and average the attention weights from block $i$ to image patch $p$ across the $16$ heads of layer $13$.
We match each block center $\mathbf{X}_i$ to the image center $\mathbf{u}_{p^\star(i)}$ of its highest-weight patch, $p^\star(i)=\arg\max_p\bar A_{i,p}^{(13)}$.
We retain matches with high attention mass and sharp peaks. \Cref{sec:interpretability} examines when such matches are reliable.

For each candidate horizontal field of view in $\{20^\circ,30^\circ,40^\circ,50^\circ,60^\circ,75^\circ,90^\circ\}$, we assume a centered principal point and initialize the pose with EPnP, RANSAC and Levenberg--Marquardt optimization.
The robust fit can reject inconsistent matches, including those from self-occluded blocks.
Writing $\pi_f$ for perspective projection at focal length $f$, we jointly refine $f$ and the extrinsics $(\mathbf{R},\mathbf{t})\in\mathrm{SE}(3)$ over the inliers with a soft-$\ell_1$ penalty:
\begin{equation}
  \min_{\mathbf{R}, \mathbf{t}, f} \sum_{i \in \mathcal{I}_{\text{inlier}}} \rho_{\text{soft-}\ell_1}\!\left(\big\|\pi_{f}(\mathbf{R}\mathbf{X}_i + \mathbf{t}) - \mathbf{u}_{p^\star(i)}\big\|_2\right).
  \label{eq:pnp_camera}
\end{equation}

We compose the fitted projection with the inverse crop transform to locate each window in the original RGB image.

\paragraph{Single-head camera probe.}
To test whether one head alone provides usable camera constraints, we pair $256$ sampled surface block centers with the highest-weight patch centers from L11/H3 and apply the same solver, including the refinement in \cref{eq:pnp_camera}.
Rotation errors range from $2.1^\circ$ to $5.7^\circ$ on the three examples in \cref{fig:attn_interpretability}.
In the image-to-3D pipeline, we average all $16$ heads of layer $13$ before selecting correspondences.

\FloatBarrier
\section{Evaluation Details}\label{app:eval}
\subsection{Automated Metrics}

\paragraph{Global 3D-to-image alignment via $\text{ULIP-2}$ and $\text{Uni3D}$.}
To measure semantic 3D alignment directly in point-cloud space, we evaluate pretrained ULIP-2~\cite{xue2024ulip2} and Uni3D~\cite{zhou2023uni3d} encoders across all $210$ benchmark cases.
For each shape, we sample $10{,}000$ surface points via Farthest Point Sampling, center and normalize the cloud to unit maximum radius, and assign uniform gray color to remove texture bias.
For the baselines, we draw the samples from $10^6$ points distributed uniformly by surface area on each mesh.
For \method at $2048^3$, we sample directly from predicted canonical surface endpoints $\mathbf{p} + \widehat{\mathbf{d}}_{\text{euc}}(\mathbf{p}) = \mathbf{p} + \big(\widehat{r}(\mathbf{p}) / R\big)\widehat{\mathbf{u}}(\mathbf{p}) \in [-0.5, 0.5]^3$ where $\widehat{r}(\mathbf{p}) < 1$ voxel.
We report the mean cosine similarity between the point-cloud embedding and the foreground-segmented reference image embedding.
All other evaluations use extracted meshes.

\paragraph{Local correspondence-guided alignment via $\text{DINO-align}$.}
Because $10\text{K}$-point global embeddings are largely insensitive to fine local relief, we also measure front-view local structural fidelity under uniform clay shading.
Using RAFT~\cite{teed2020raft} optical flow between the foreground-cropped reference RGB image and the front-view clay render, we select five low-overlap $128 \times 128$ salient foreground patches in the reference image, transfer their centers to extract corresponding $128 \times 128$ clay crops, and average the cosine similarities of their DINOv3-ViT-L/16~\cite{simeoni2025dinov3} class embeddings.

\paragraph{Normal-map detail coverage $A_{b8}$ and organization $DQ_{b8}$.}
We characterize surface detail with two complementary normal-map metrics inspired by MeshyBench~\cite{meshy2026meshybench}.
We compute both metrics over front, left, back, and right orthographic views rendered on a $512 \times 512$ canvas with a $448$-pixel object extent:
\begin{itemize}
  \item \emph{Detail Coverage $A_{b8}$:} Dividing each $512 \times 512$ normal map into non-overlapping $8 \times 8$ pixel blocks entirely inside the foreground silhouette, $A_{b8}$ reports the percentage of valid blocks pooled across all four views whose pairwise angular spread among four quadrant-sampled normals exceeds $2^\circ$.
  \item \emph{Detail Organization Quality $DQ_{b8}$:} Projecting all $64$ normals of each active $8 \times 8$ block onto the local tangent plane via PCA, coherent ridges and grooves concentrate variation along a principal axis whereas random roughness scatters normals isotropically. Letting $H_\perp \in [0, 1]$ denote the normalized Shannon entropy of the perpendicular tilt distribution, $DQ_{b8} = \operatorname{clip}(1 - H_\perp, 0, 1) \times 100\%$ averages directional organization across spread strata and valid views.
\end{itemize}

\subsection{Multimodal Geometry Ratings}

We use OpenAI GPT-6 Astra~\cite{openai2026gpt6astra} as the designated judge.

For each case, we render all five candidates from the same four orthographic views (front, left, back, right) at $1024\times1024$. Camera-space normals and ambient-occlusion clay shading give $40$ renders in total.
We assign random anonymous IDs and present the five candidates side by side in two separate packets. The judge scores each candidate from $1$ to $5$ on each axis (\cref{tab:llm_rubric}).
\begin{itemize}
  \item \emph{Intrinsic geometry ($S,R,C$).} The judge sees only the $40$ renders.
  \item \emph{Reference fidelity ($F$).} We add the input image and a checklist of visible parts and spatial relations. The judge checks visible features from the front and part separation from the sides and back, allowing plausible completions of unseen surfaces.
\end{itemize}

The reported means include five earlier unblinded pilot cases and two fidelity assessments for which we could not confirm the runtime model identity.

\begin{table}[!htbp]
  \centering
  \small
  \setlength{\tabcolsep}{4pt}
  \renewcommand{\arraystretch}{1.3}
  \begin{tabular}{@{}c*{4}{>{\raggedright\arraybackslash}p{0.211\textwidth}}@{}}
    \toprule
    \textbf{Score} & \textbf{Structural Soundness $S$} & \textbf{Reference Fidelity $F$} & \textbf{Organized Detail Richness $R$} & \textbf{Surface Cleanliness $C$} \\
    \midrule
    \textbf{1} & Main structural organization fails; no coherent 3D whole. & Core visible subject or primary requirements essentially absent. & Coarse form with almost no meaningful local detail. & Severe, widespread artifacts obscure the underlying form. \\
    \textbf{2} & Multiple major organization, connection, or support failures. & Multiple major parts, shapes, or spatial relations substantially wrong. & Sparse detail with little hierarchy or scale variety. & Multiple severe or extensive surface artifacts and damaged areas. \\
    \textbf{3} & Main structure holds together, with conspicuous local problems. & Core subject corresponds, but with important deviations or detail loss. & Meaningful local detail with some hierarchical organization. & Recurrent conspicuous artifacts across local regions. \\
    \textbf{4} & Coherent overall structure with only limited local problems. & Global shape and main parts correspond well, with limited deviations. & Rich, organized multi-scale geometric detail. & Generally clean surface with only limited local artifacts. \\
    \textbf{5} & No substantive visible structural incoherence across views. & No substantive discrepancy in global, part, or detail features. & Very rich, organized multi-scale detail and structural variety. & No substantive visible unintended surface artifact. \\
    \bottomrule
  \end{tabular}
  \caption{\textbf{Ordinal $1$--$5$ rubric for multimodal LLM geometry evaluation.} Intrinsic axes ($S, R, C$) are graded without the reference image; Reference Fidelity ($F$) is graded in a separate reference-conditioned packet.}
  \label{tab:llm_rubric}
\end{table}

\FloatBarrier
\subsection{Human Preference Protocol}

Raters compared the reference with four-view clay and normal renders of the two anonymous candidates. The criteria were fidelity, structure, detail sharpness and surface cleanliness. Each of the $14$ questionnaires covered $50$ distinct cases sampled without replacement. We count ties in the denominator.

\begin{table}[!htbp]
  \centering
  \small
  \renewcommand{\arraystretch}{1.3}
  \setlength{\tabcolsep}{8pt}
  \begin{tabular}{@{}lcccc@{}}
    \toprule
    \textbf{Baseline Opponent} & \textbf{\textsc{Trellis.3} Wins} & \textbf{Ties} & \textbf{Baseline Wins} & \textbf{Total Trials} \\
    \midrule
    vs.\ \textsc{Trellis.2}~\cite{xiang2025trellis2} & $151$ / $83.9\%$ & $10$ / $5.6\%$ & $19$ / $10.6\%$ & $180$ \\
    vs.\ Pixal3D~\cite{li2026pixal3d} & $120$ / $70.6\%$ & $18$ / $10.6\%$ & $32$ / $18.8\%$ & $170$ \\
    vs.\ Hi3D 1.0~\cite{hi3d2026hi3d1,li2025sparc3d} & $132$ / $90.4\%$ & $6$ / $4.1\%$ & $8$ / $5.5\%$ & $146$ \\
    vs.\ UltraShape~\cite{jia2025ultrashape} & $196$ / $96.1\%$ & $1$ / $0.5\%$ & $7$ / $3.4\%$ & $204$ \\
    \midrule
    \textbf{All Comparisons} & $\mathbf{599}$ / $\mathbf{85.6\%}$ & $35$ / $5.0\%$ & $66$ / $9.4\%$ & $700$ \\
    \bottomrule
  \end{tabular}
  \caption{\textbf{Detailed pairwise human user study statistics} corresponding to \cref{fig:user_study} (ties retained in denominator).}
  \label{tab:user_study_details}
\end{table}

\FloatBarrier
\section{Additional Qualitative Results}\label{app:gallery}

\begin{figure}[!htbp]
  \centering
  \newcommand{\partpanel}[2]{\includegraphics[width=0.42\textwidth,viewport=#1 #2,clip]{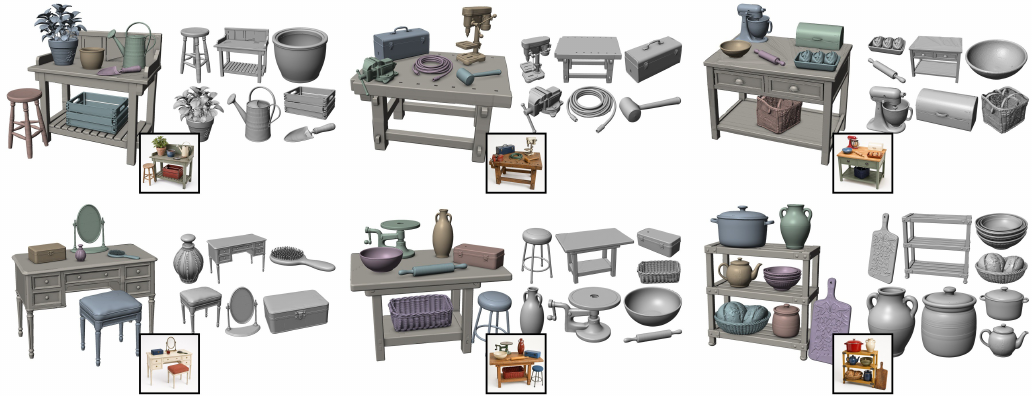}}
  \partpanel{0 95bp}{165bp 189.75bp}\quad
  \partpanel{165bp 95bp}{332bp 189.75bp}\par
  \smallskip
  \partpanel{332bp 95bp}{495bp 189.75bp}\quad
  \partpanel{0 0}{165bp 95bp}\par
  \smallskip
  \partpanel{165bp 0}{332bp 95bp}\quad
  \partpanel{332bp 0}{495bp 95bp}
  \caption{\textbf{Whole-to-part decomposition.} Each of the six examples shows a color-coded assembly in world coordinates (left) and its six to eight individual parts (right). Insets show the input images.}
  \label{fig:part_gallery}
\end{figure}

\begin{figure}[p]
  \centering
  \includegraphics[width=\textwidth]{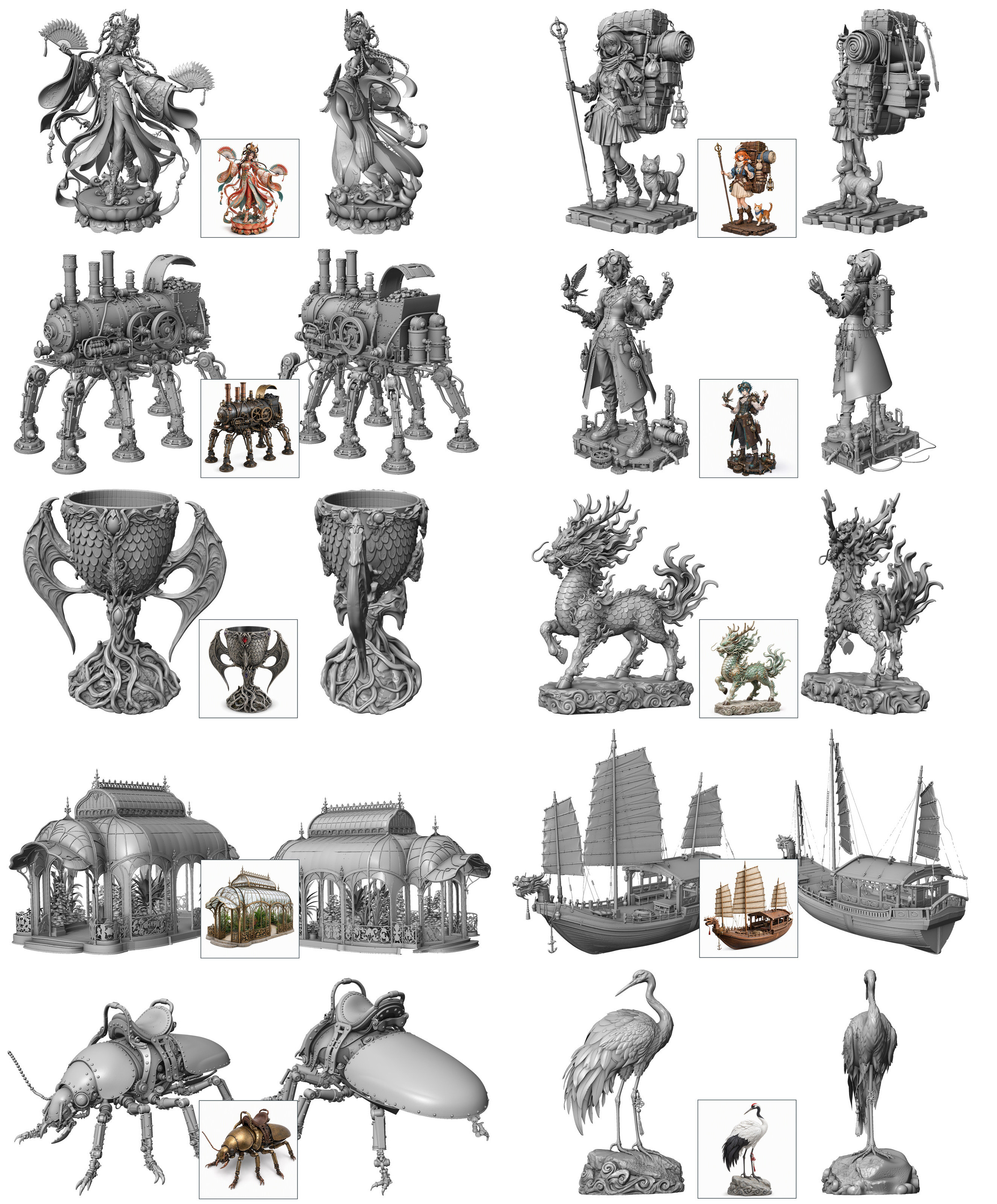}
  \caption{\textbf{Additional single-image results at $2048^3$.} Each pair shows complementary views of the same generated mesh. Insets show the input images.}
  \label{fig:more_our_results}
\end{figure}

\begin{figure}[p]
  \centering
  \includegraphics[width=\textwidth,height=\dimexpr\textheight-60pt\relax,keepaspectratio]{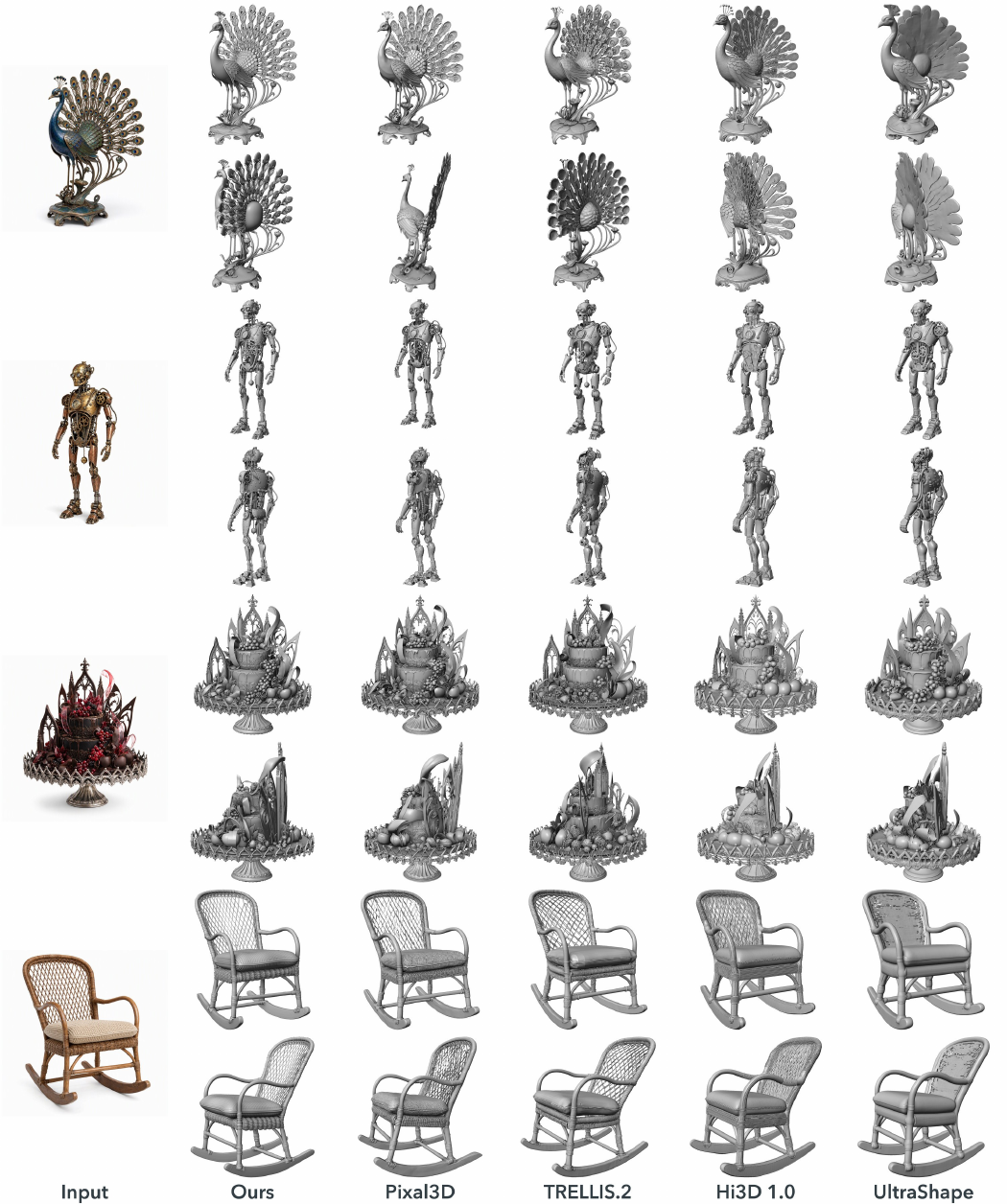}
  \caption{\textbf{Extended qualitative image-to-3D baseline comparisons} (left to right: input RGB, \textsc{Trellis.3}, Pixal3D, \textsc{Trellis.2}, Hi3D~1.0, and UltraShape).}
  \label{fig:more_comparison}
\end{figure}

\Cref{fig:part_gallery} shows six additional examples of the part decomposition workflow in \cref{sec:wf_part}. \Cref{fig:more_our_results} shows complementary views of assets generated with the RGB-only pipeline of \cref{sec:pipeline}, and \cref{fig:more_comparison} compares the five image-to-3D pipelines.

\FloatBarrier
\end{document}